\documentclass[11pt]{article}
\usepackage[margin=1.15in]{geometry}
\usepackage[protrusion=true,expansion=false]{microtype}
\usepackage{graphicx} 
\usepackage[super,comma,sort&compress]{natbib} 
\usepackage{amsmath}
\usepackage{amssymb}
\usepackage{booktabs}
\usepackage{array}
\usepackage{tabularx}
\usepackage[hyphens]{url}
\usepackage{xcolor}
\usepackage[font=small,labelfont=bf]{caption}
\usepackage[section]{placeins} 
\usepackage{tikz}
\usetikzlibrary{positioning, fit, arrows.meta, backgrounds, calc}
\definecolor{NavyLink}{HTML}{1B3B6F}
\usepackage[colorlinks=true, linkcolor=NavyLink, citecolor=NavyLink, urlcolor=NavyLink, pdfborder={0 0 0}]{hyperref}
\title{Multi-Agent Differentiable Simulators}
\author{\makebox[0pt][c]{Matias Urz\'ua$^{1,2}$, Anisoara Calinescu$^{1,2}$ and Michael Wooldridge$^{2,3}$}\\[6pt]
\small $^{1}$British Open-ended Learning and Discovery Lab (BOLD), University of Oxford\\
\small $^{2}$Department of Computer Science, University of Oxford\\
\small $^{3}$Science of Fundamental AI Research Lab (SOFAIR)}
\date{December 2026}

\begin{document}

\maketitle

\begin{abstract}
Differentiable simulators let gradient methods fit dynamical systems to data,
yet multi-agent systems have largely stayed outside this shift. We define the
multi-agent differentiable simulator (MADS) by six requirements, namely differentiable
discrete decisions, multiple agent types, typed interaction networks,
agent--aggregate feedback, a four-tier certainty prior and confined learning.
Known facts enter from exact invariants down to behavioural rules, so gradients
update only what that prior leaves open. We enforce this contract before
compilation in \texttt{mads-jax}, a reusable JAX library, and build the
Differentiable Agent-Based Simulator (DABS) for France (38,219 agents, zero
balance-sheet discrepancies). On one GH200 graphics processor, backward
(reverse-mode) differentiation computes exact derivatives of the smoothed program
for eight forecasts across 84 parameters in 27.94 milliseconds (2.80 simulations
against 85 for finite differences). Across 48 unseen quarters (2008Q1--2019Q4),
annual gradient training cuts the 33-run ensemble's mean squared forecast error
from 0.4122 untrained to 0.3577 trained (down 0.0545 squared percentage points,
or 13.2 per cent, 90 per cent interval $[-0.0804, -0.0287]$). On identical
96-core Xeon processors, DABS calibrates 84 parameters 520 to 4,159 times faster
per run than a seven-parameter gradient-free benchmark across one to eight binary
settings (2,741 to 21,924 times on one H200). All 33 trained models reproduce
four held-out stylised facts. Post-hoc interval calibration ensures that target 90 per cent prediction
intervals contain 88.9 per cent of unseen outcomes (up from 11.1 per cent raw). Gradients optimise an
eight-quarter downturn policy path in 5.49 seconds, whereas breaking accounting
conservation understates true policy cost by 30.4 per cent, under-eases policy
rates by 48.8 basis points and more than triples excess public debt.
\end{abstract}

\section{Introduction}\label{sec:intro}

Differentiable simulation turns a mechanistic model into a trainable
\emph{differentiable program}, that is, code whose exact parameter derivatives
come from automatic differentiation (computing sensitivities forward or backward
across simulated steps) \cite{baydin2018automatic, degrave2019differentiable,
newbury2024review}. Simulators of this kind are now fitted with the gradient
methods of deep learning in weather and climate \cite{kochkov2024neuralgcm},
neuroscience \cite{deistler2025jaxley}, molecular dynamics
\cite{schoenholz2020jaxmd}, control of physical systems
\cite{holl2020controlpdes} and robotics \cite{degrave2019differentiable}.

A simulator written as a differentiable program inherits the machinery that lets
deep learning scale. Automatic differentiation \cite{baydin2018automatic}
supplies exact gradients, and deep-learning optimisers use them to fit very many
parameters at once. Graphics processing units (GPUs) advance many agents in one
batched operation, while neural networks can stand in for parts of a model that
theory leaves open. A molecular-dynamics simulator written in JAX
\cite{bradbury2018jax} scales to hundreds of thousands of particles on one
graphics processor \cite{schoenholz2020jaxmd}, and Jaxley uses the same
acceleration to fit large biophysical neuron models by gradients
\cite{deistler2025jaxley}. The hybrid weather model NeuralGCM simulates 70,000
days in 24 hours on one tensor processing unit, whereas a high-resolution
conventional model simulates 19 days on 13,824 processor cores
\cite{kochkov2024neuralgcm}.

Multi-agent systems are a natural but harder target. Their state is a population
of heterogeneous agents, their dynamics run through discrete decisions such as a
worker's hiring, a voter's switch of party or a cell's division, and their agents
interact through several networks at once. Agent-based models of this kind are
usually fitted by gradient-free search or by simulation-based inference, both of
which explore the parameter space through repeated forward runs
\cite{dyer2024blackbox, wood2010synthetic, cranmer2020sbi}. The cost grows
rapidly with the number of parameters and limits how much of a model can be
learned from data \cite{axtell2025abm}.

Differentiable agent-based models now exist and have been calibrated, analysed
for sensitivity and estimated by Bayesian methods \cite{andelfinger2022towards,
chopra2023gradabm, chopra2023agenttorch, dyer2023gradient,
quera2023dontsimulate, quera2023challenges, quera2025autodiff,
hamid2025supplychain}. GradABM simulates populations of a million agents in a few
seconds on commodity hardware \cite{chopra2023gradabm}, so these models already
use the hardware and the learned components of deep learning. They are
deliberately parsimonious, however, usually a single population interacting over
one contact or production network without conservation constraints. Structurally
rich multi-agent models with full accounting \cite{caiani2016agentbased}, such as
the macroeconomic models that forecast competitively with statistical benchmarks
\cite{poledna2023forecasting, wiese2024forecasting}, are calibrated without
gradients and contain no learned components.

Neighbouring approaches keep less of the structure explicit. Surrogates (black-box
emulators learned from a simulator's output) \cite{casert2024transformers,
cozzi2025gdn, dyer2024surrogates} preserve a conservation law only insofar as the
emulator learns it. Deep-learning solvers of equilibrium models select one path
among many by boundary conditions that the solvers themselves do not impose
\cite{maliar2021deep, azinovic2022deep, fernandezvillaverde2023financial,
ebrahimikahou2025spooky}, whereas a rollout of a simulator has one path for each
parameter value and seed. Prior-data fitted networks estimate predictions and
treatment effects from a dataset read as context \cite{hollmann2025tabpfn,
balazadeh2025causalpfn, ma2026causalfm}, but their identification assumes that
one unit's outcome does not depend on another's treatment
\cite{imbens2015causal}, which interacting agents violate. Language-model agents
pursue behavioural realism \cite{horton2023homosilicus, argyle2023outofone,
li2024econagent, gao2024llmabm}, but no gradient links their aggregate outcomes
to adjustable quantities. They now reach millions of agents, through shared
archetypes or persona libraries \cite{chopra2025agency, li2026matraix}, but they
can flatten the groups they represent \cite{wang2025flatten}. There is therefore
room for a contribution that keeps a multi-agent model structurally informed and
differentiable at once.

This paper is a first step on a broader question, namely how the methods of deep
learning can make multi-agent simulations fast and realistic enough to study real
economies and social systems. It asks how a simulator can keep known structural
facts exact while gradients train its uncertain parts. Using France as our
testbed, we measure how fast exact derivatives run as horizons and populations
grow and test whether gradient training improves unseen-data (out-of-sample)
forecasts over untrained models and standard baselines. We also check how
gradient confinement and a neural consumption rule behave inside a closed
double-entry ledger, and test whether direct gradients solve dynamic policy and
reverse stress-testing problems. Later work is left to apply the engine across
multiple countries or cities and to build full instances outside economics.

We make three contributions. First, we define the multi-agent differentiable
simulator as a model class through six requirements, each set out and audited in
its own subsection (Section~\ref{sec:class}, Table~\ref{tab:commitments}).
Second, we place a four-tier certainty ranking at the centre of that class and
implement it in \texttt{mads-jax}, a reusable JAX library \cite{bradbury2018jax}
that enforces ontology rules, double-entry transfers and gradient confinement
before compilation (Section~\ref{sec:madsjax}). That prior routes domain
knowledge onto six machine-learning pipeline stages, blocking gradients from
exact invariants, dated institutional records and numerical smoothing
temperatures.

Third, we build the Differentiable Agent-Based Simulator (DABS) for firms,
households, banks, a government, a central bank and a foreign sector, separating
its conserved accounting core from data-supplied institutional tables and opening
balance sheets. Alongside two compact non-economic reference models in
\texttt{mads-jax}, we evaluate DABS end to end on French national accounts.
Backward (reverse-mode) gradients remain inexpensive, and expanding-window
training from 33 perturbed parameter sets improves forecasts over the untrained
ensemble and standard baselines. Confinement tests quantify the policy cost of
breaking accounting conservation, while direct gradients solve dynamic monetary
policy and 18-industry reverse stress tests (Section~\ref{sec:results}).

The remainder of the paper follows this sequence directly.
Section~\ref{sec:class} defines the six requirements and their compile-time
enforcement in \texttt{mads-jax}. Sections~\ref{sec:dabs} to~\ref{sec:results}
build, calibrate and evaluate DABS on French national accounts, and
Sections~\ref{sec:discussion} and~\ref{sec:conclusion} discuss runtime
trade-offs, identification limits and future directions.

\section{The model class}\label{sec:class}\label{sec:properties}

A multi-agent differentiable simulator advances a state $s_t$, a typed population
of agents coupled to an aggregate layer, by a step operator composed of ordered
phases,
\begin{equation}\label{eq:step}
s_{t+1} = F_{\theta}(s_t) := \left(\varphi_{K}\circ\cdots\circ\varphi_1\right)(s_t;\,\theta),
\end{equation}
each a differentiable map that reads and writes named fields of the state. We
define the class by six characteristics of this operator. The first makes the
operator trainable (Section~\ref{sec:c0}). The next three fix what is simulated,
namely agents of several types (Section~\ref{sec:c1}) interacting along several
kinds of edge (Section~\ref{sec:c2}) and coupled to the aggregates they produce
(Section~\ref{sec:c3}). The last two govern what may be learned. Known facts about
the system are written into the model and ranked by how certain they are
(Section~\ref{sec:prior}), and training reaches only what that ranking leaves open
(Section~\ref{sec:confine}). Each subsection states the characteristic, argues why
a simulator of this kind needs it, describes how DABS realises it and where it needs further improvement.
Table~\ref{tab:commitments} scores DABS and neighbouring systems on all six.

\subsection{Differentiability (C0)}\label{sec:c0}

The step operator must be differentiable with respect to every trained parameter
along the paths that reach the training objective (loss), including where agents
make discrete choices, with derivatives taken by reverse mode through the unrolled
trajectory. A multi-agent model has many parameters, and
gradient-free calibration explores them by repeated forward runs whose cost grows
rapidly with their number \cite{dyer2024blackbox, axtell2025abm}. Reverse mode
returns the derivatives of a scalar output with respect to every parameter at a
small multiple of the cost of one simulation \cite{baydin2018automatic}. This cost makes gradient fitting of many
parameters affordable, and it lets the optimisers of deep learning carry over.

Computing cost limits scale as well. Even without gradients, Wiese et al.\
\cite{wiese2024forecasting} let one simulated agent stand for 1,000 real ones to
manage computational complexity, and calibrate their model by running $10^6$
simulations for each of 8 settings of three binary switches. Gradients replace
these repeated runs but add a memory cost. Reverse mode must store the state at
every simulated step \cite{gruslys2016memory}, so its memory grows with the number
of agents times the number of steps. Checkpointing stores only some states and
recomputes the rest during the backward pass. It cuts memory to the square root of
the number of steps for the cost of one extra forward pass, or to logarithmic
growth with more recomputation \cite{chen2016sublinear}. For sequences of 1,000
steps, one such scheme saves 95 per cent of memory for one third more time per step
\cite{gruslys2016memory}.

The obstacle is that agents decide discretely. A worker is matched or not, a person
adopts an opinion or not, a cell divides or not. Smoothing any discrete rule alters
the simulated map near its corners and thresholds, where the derivative or the value
itself jumps. Relaxing an operation that no trained parameter depends on therefore
adds approximation bias without supplying a gradient. The class thus scopes smoothing to the active gradient path. Discrete operations
that lie on a causal path from a trained parameter to the training loss are
replaced by named smooth relaxations (smooth surrogates) that recover the
original rule as a smoothing temperature $\tau$ falls to zero, as in earlier
differentiable agent-based models of traffic and epidemics
\cite{andelfinger2022towards, chopra2023gradabm}. Each smooth relaxation states
its approximation bias near the non-differentiable point. Discrete operations that do not enter training, or that
mark ontologically indivisible boundaries with no sound relaxation, remain exact
and are recorded explicitly as unsmoothed boundaries rather than relaxed without
purpose.

\emph{In DABS.} Most operations of the agents' rules that are not differentiable are replaced by
one of three smooth surrogates (Section~\ref{sec:dabs} lists the exceptions),
\begin{align}
\operatorname{smin}_\tau(a,b) &= -\tau\log\!\left(e^{-a/\tau}+e^{-b/\tau}\right),\label{eq:smin}\\
\operatorname{srelu}_\tau(x) &= \tau\log\!\left(1+e^{x/\tau}\right),\label{eq:srelu}\\
\operatorname{sstep}_\tau(x,c) &= \sigma\!\left((x-c)/\tau\right),\label{eq:sstep}
\end{align}
where $\sigma(z) = (1 + e^{-z})^{-1}$ is the logistic sigmoid, $c$ is the
decision threshold and $\tau > 0$ sets the smoothing width.

The relaxation is biased near kinks, since $\operatorname{srelu}_\tau(0)=\tau\log 2$,
$\operatorname{smin}_\tau(a,a)=a-\tau\log 2$ and $\operatorname{sstep}_\tau(c,c)=1/2$,
so a floored stock that should rest at zero is held slightly above it. Parameters
with a sign or range restriction are passed through positive or bounded maps. The temperatures are fixed numerical settings and are excluded from training by
confinement (Section~\ref{sec:confine}). Using batched vector--Jacobian products
(where the Jacobian holds first derivatives) on one GH200 graphics processor,
reverse-mode differentiation returns the derivatives of eight forecasts with
respect to 84 parameters at the cost of 2.80 simulations (Section~\ref{sec:compute}).

\subsection{Agent types (C1)}\label{sec:c1}

The agents of a MADS fall into types, and each type carries its own state fields
and its own decision rules. Many questions asked of a multi-agent system are
questions about types. Who carries a shock, who gains from a policy and where a
cascade starts can only be answered if the model keeps the carriers apart. A model with one population can group results by agent attributes, yet every
individual still follows the same decision rule.

Outside economics the types are familiar. Individual-based models in ecology
represent individuals of different species or life stages, each with its own rules
\cite{grimm2005individual}. An epidemic simulator separates people by age or
setting, and a political simulation would separate voters, parties and media
outlets.

\emph{In DABS.} Six types of agent interact, namely firms, households, banks, a
government, a central bank and a foreign sector. The French instantiation holds
6,480 firms, 360 in each of 18 industries, and 31,702 households, 2,882 in
each of 11 income groups, beside 34 banks (Section~\ref{sec:dabs}).
Agent types let the model say who carries a shock, for instance which industries
bear a stress. GradABM has one agent class, so it groups shocks by agent attributes without
giving separate rules to distinct sectors or actors. In this French instantiation,
heterogeneity lies between industries and income groups, however. For
simplicity, firms within an industry begin identical and differ only through their
banks, and households within an income group differ only along a fixed grid.

\subsection{Typed relations (C2)}\label{sec:c2}

Agents interact along edges of several kinds, and each kind carries its own flow
or influence. The interaction graph is therefore multi-relational. A shock reaches
an agent through distinct channels, and a model can weigh one channel against
another only if the channels are separate in the model. A single merged network shows which agents are linked without separating which
type of flow connects them.

Epidemic simulators already work this way. They separate contacts in households,
schools, workplaces and the wider community, because each setting transmits
differently and interventions such as school and workplace closures act on
particular settings \cite{ferguson2006strategies, kerr2021covasim}. Supply chains separate the
production network from the credit and trade networks.

\emph{In DABS.} Real edges carry goods, labour, trade and inputs bought from other
industries. Financial edges carry credit, deposits and bonds, and policy edges carry
the policy rate, taxes and transfers (Figure~\ref{fig:graph}). Distinct edges let a
shock be followed across channels and allow a policy instrument, such as the
central bank's policy rate or income tax, to be weighed against sectoral trade and
labour shocks (Section~\ref{sec:stress}). GradABM runs on a single contact network,
and AgentTorch supports several networks only in part. 

\subsection{Agent--aggregate feedback (C3)}\label{sec:c3}

The aggregates computed from agents' states at one step are inputs to agents'
decisions at the next. This loop makes aggregate dynamics emergent
rather than imposed. Agents respond to the conditions their own decisions produced,
and rules of an institution can respond to an aggregate, as a policy rule responds
to unemployment. The loop also means that one agent's outcome depends on others'
treatment, which violates the no-interference assumption of methods that estimate
effects from a dataset read as context \cite{imbens2015causal}.

The same loop appears outside economics. In an epidemic, awareness of an outbreak
spreads, people change their behaviour, and the course of the outbreak changes in
turn \cite{funk2009awareness}. In opinion dynamics, each agent moves towards
the opinions it meets, and the distribution of opinions it meets is the product of
earlier moves \cite{deffuant2000mixing}.

\emph{In DABS.} Agents respond to the aggregates their own decisions produced one
quarter before (Figure~\ref{fig:phases}). Historical training holds the policy rate
at its opening value, whereas the downturn exercise in Section~\ref{sec:stress}
optimises a dynamic eight-quarter policy-rate trajectory directly through this
feedback loop. Several loops remain simplified in DABS (Section~\ref{sec:dabs},
Simplifications).

\subsection{Structural prior (C4)}\label{sec:prior}

A multi-agent simulator is almost always fitted to a system about which something
is already known, and the class requires that this knowledge enter the model as
structure. The requirement follows from the ratio of parameters to data. A
simulator of an economy, an epidemic or an electorate generally has many more parameters
than its observed aggregates can determine. In DABS, at the hand-set parameter values of the 2019Q1 annual re-estimation
(refit), the Jacobian (the matrix of partial derivatives) of the scored forecasts with
respect to all 84 trained values has only 4 singular values above a tenth of the
largest (15 above a hundredth). A trainable model with far more parameters than
informative data fits easily and identifies little. Adding domain structure does not by itself identify every free parameter. Instead,
it shrinks what must be learned and exposes which remaining directions the data
fail to determine, playing the role of an inductive bias in machine learning
\cite{battaglia2018relational}.

Work on physics-informed and informed machine learning catalogues where prior
knowledge can enter a learning pipeline. Brunton and Kutz split the
machine-learning process into five stages covering problem formulation, data
curation, model architecture, loss design and optimisation
\cite{brunton2021fluid, brunton2022datadriven}. Scientific simulation adds a sixth stage for out-of-sample evaluation on unseen
data and model revision, extending explainable informed learning loops
\cite{beckh2021explainable}. Surveys of
informed and theory-guided learning group these integration points into training
data, the hypothesis set, the learning algorithm and the final hypothesis
\cite{vonrueden2023informed, karpatne2017tgds, willard2022integrating,
karniadakis2021physics, thuerey2021pbdl}. Geometric deep learning builds hard
architectural layers from spatial symmetry groups \cite{bronstein2021geometric}.
Modular causal priors likewise help learned systems handle interventions outside
the training distribution \cite{goyal2022inductive}. Differentiable physical
simulators already hold exact governing equations inside architectures or
solvers, including Hamiltonian and Lagrangian networks
\cite{greydanus2019hamiltonian, cranmer2020lagrangian}, equivariant and graph
dynamics \cite{wang2020symmetry, sanchezgonzalez2020learning}, solver-in-the-loop
fluid, climate and neuron models \cite{kochkov2021machine, um2020solver,
kochkov2024neuralgcm, deistler2025jaxley}, universal differential equations
\cite{rackauckas2020universal} and differentiable physics frameworks
\cite{hu2020difftaichi, schoenholz2020jaxmd, degrave2019differentiable}.
Physics-informed networks instead put equations into soft loss penalties
\cite{raissi2019pinn}. A comparative study of power-system dynamics shows that
hard-constrained differentiable programming converges faster than soft penalties
and keeps exact structural entries in control Jacobians \cite{kang2026knowledge}.
That study explicitly restricts its decision rule to two extremes where governing
equations are either fully known or fully unknown.

Complex multi-agent systems sit between those extremes. Economies, epidemics and
social networks lack universal governing laws or spatial symmetry groups. They
are not blank slates either, because they combine exact accounting definitions
with dated institutional records, empirical regularities and tentative
behavioural hypotheses. Existing informed machine-learning taxonomies remain
descriptive and note that one algebraic constraint enters the architecture in one
study, the loss in another and output post-processing in a third
\cite{vonrueden2023informed}. Aiming a gradient optimiser at an under-identified
multi-agent program without a certainty-based routing rule invites
proxy-objective exploitation \cite{skalse2022rewardgaming}. Putting a
conservation identity into a soft loss lets accounting leak, while adding an
output corrector outside the ledger hides phantom balances. Hard-coding an
empirical regularity into the step equations removes independent tests of
emergence, and leaving a smoothing temperature trainable lets gradients distort
numerical smoothing widths. Earlier differentiable agent-based models encode
behavioural rules without ranking them by certainty \cite{chopra2023gradabm,
andelfinger2022towards, quera2023dontsimulate}. To our knowledge, no prior system
compiles a four-tier certainty ranking into pipeline-stage routing, gradient
confinement and disjoint validation checks inside a differentiable multi-agent
simulator (Table~\ref{tab:pipeline_tiers}).

\begin{table}[!htbp]
\centering
\footnotesize
\setlength{\tabcolsep}{3.5pt}
\begin{tabularx}{\textwidth}{@{}ll>{\hsize=1.15\hsize\raggedright\arraybackslash}X>{\hsize=0.85\hsize\raggedright\arraybackslash}X@{}}
\toprule
Pipeline stage & Epistemic tier & Program role and gradient access & Failure mode prevented \\
\midrule
1. Formulation & All tiers & Typed state space, agent classes and separation of system rules from smoothing settings & Silent conflation of model assumptions with approximation settings \\
\addlinespace[4pt]
2. Data curation & Tier 1 & Dated enacted rules, external inputs and measured constants with bounds, gradients blocked & Overwriting known institutional records to fit aggregate noise \\
\addlinespace[4pt]
3. Architecture & Tier 0 \& Tier 3 slots & Exact constitutive invariants by construction, declared parametric or neural behavioural-rule interfaces & Conservation leaks and phantom accounting balances \\
\addlinespace[4pt]
4. Loss design & Tier 2a & Primary data loss plus pre-declared auxiliary regularities only, never Tier-0 invariants & Under-identification without weakening hard invariants \\
\addlinespace[4pt]
5. Optimisation & Tier 3 only & Gradients confined strictly to Tier-3 weights and optional initial state, temperatures held & Optimiser distorting smoothing temperatures or fixed records \\
\addlinespace[4pt]
6. Evaluation \& revision & Tier 2b \& audits & Disjoint held-out regularities, Jacobian rank checks and revision ordered Tier 3 to Tier 1 & Validation leakage and ad-hoc debugging after forecast misses \\
\bottomrule
\end{tabularx}
\caption{Routing prior knowledge onto machine-learning pipeline stages by
epistemic certainty. Extending the five training stages of physics-informed
machine learning \cite{brunton2021fluid, brunton2022datadriven} with an explicit
evaluation and revision stage \cite{beckh2021explainable}, the four MADS tiers
assign every quantity a program role, gradient permission and revision order.
Tier~2 splits into pre-declared auxiliary loss penalties (Tier~2a) and strictly
held-out validation targets (Tier~2b).}
\label{tab:pipeline_tiers}
\end{table}

Ordering domain knowledge by certainty turns a descriptive list of pipeline
injection points into an executable routing rule. This routing rule also
operationalises a failure-diagnosis problem studied in software engineering,
formal ontology \cite{gruber1993translation, guarino1998formal}, symbolic belief
revision \cite{alchourron1985logic, gardenfors1988knowledge} and the philosophy of
science \cite{duhem1954aim}. When a simulator misses an out-of-sample forecast,
that failure refutes its code, data and behavioural rules together, so a modeller
needs an explicit revision order. Quine pictured knowledge as a web revised first
at its outer edges \cite{quine1951two}, while Lakatos split a shielded hard core
from a mutable protective belt \cite{lakatos1970falsification}. A MADS turns that
ordering into four executable tiers. Each tier fixes where a quantity sits in the
pipeline, how a test checks it, whether gradients may touch it and how early a
modeller revises it after failure.

\emph{Tier 0, invariants.} Some statements hold because they define
the quantities of the domain rather than describe their behaviour. They are
constitutive principles, which make measurement in a
domain possible rather than being confirmed by it \cite{friedman2001dynamics}.
In an economy
every payment is an outflow for one agent and an inflow for another, and every
financial asset is a liability of someone else \cite{godley2007monetary}. In a
compartmental epidemic model individuals move between compartments but are neither
created nor destroyed by the transmission process \cite{kermack1927contribution}.
In a tissue, cells appear only by division and disappear only by death, and a
molecule changes only by secretion, uptake, decay and diffusion.
Such statements are not tested against data. They are enforced exactly, by writing
every change of a conserved quantity as a transfer computed from the agents'
decisions, so that the identity holds for every parameter value. A violation is
then a programming error and never a finding. This differs from a soft penalty,
as in physics-informed networks \cite{raissi2019pinn}, which makes a violation
costly but leaves it possible. The tier may also be empty. A model of opinion
formation \cite{deffuant2000mixing} has no quantity that its agents must conserve
by definition. Its symmetric update keeps the mean opinion constant, but as a
consequence of the rule, and nothing is enforced. Where a domain has constitutive identities, the model must enforce them directly,
while domains without conserved quantities can leave Tier 0 empty. Double-entry
accounting is the economic instance of this tier.

\emph{Tier 1, contingent constraints.} Other statements hold not by definition but
because something sets and enforces them for a period or in a setting, so they
could have been otherwise. In an economy or a society the source is an institution,
which declares and enforces its rules \cite{searle1995construction}, such as a tax
schedule, a statutory contribution rate, a central bank's mandate, a vaccination
schedule or an electoral formula. In a tissue it is the setting the cells live in,
such as a drug-dosing protocol or the oxygen and nutrients supplied. Each
constraint carries the dates or conditions over which it holds, and each is read
from the record that establishes it rather than estimated. A fitted reaction
function belongs elsewhere.
A rule that summarises how a central bank has set rates describes past behaviour
rather than a statutory constraint, so it belongs among the behavioural rules of
Tier 3. Contingent constraints take three documentary forms
covering enacted rules with validity dates and a regime label (identifying the
institutional period), dated external series and measured structural constants
such as input-output shares or effective tax rates. Statistical tables and effective rates
carry measurement and revision error. This framework attaches documentary
uncertainty intervals to measured constants and checks sensitivity through
fixed-part swaps across those bounds instead of opening institutional tables to
gradients.

\emph{Tier 2, regularities.} Some patterns recur across populations, periods and
settings without being constitutive, such as the heavy-tailed distribution of firm
sizes \cite{axtell2001zipf}, homophily across many kinds of social tie
\cite{mcpherson2001birds}, or the layered structure of tumour spheroids, a dividing
rim around a quiescent layer and a necrotic core, which cell-based models of
several cell lines reproduce \cite{metzcar2019review}. Economists call patterns of
this kind stylised facts \cite{kaldor1961capital}. They are not written into the
step equations, because hard-coding a pattern removes the test of whether it arises
from interaction. A MADS instead assigns each declared regularity to one of two
disjoint roles before training begins. Regularities in the first role (Tier~2a) enter the
training loss as soft penalties, inspired by physics-informed neural networks
\cite{raissi2019pinn}, to supply cross-sectional or structural signal where
aggregate time series leave behavioural parameters under-identified. Unlike a
physics-informed network, which places conservation laws themselves in the loss as
soft penalties, a MADS enforces Tier-0 invariants exactly in the program and
restricts soft penalties to empirical regularities of Tier 2. Regularities in the
second role (Tier~2b) stay strictly outside the loss and serve as held-out validation targets
that a trained model must reproduce. Because optimising against a regularity
prevents it from serving as an independent test of emergence, no regularity may
occupy both roles at once. This split refines the final-hypothesis stage of
informed machine learning \cite{vonrueden2023informed}, which places output
post-processing beside plausibility checking. In a multi-agent simulator,
unconstrained output post-processing breaks conservation laws and stays forbidden.
Strictly held-out Tier-2 regularities remain in that final stage as independent
tests of emergence that never re-enter the loss. Strict
regularities between events are rare in open social systems
\cite{lawson1997economics}. A regularity of this tier is a phenomenon in the sense of Bogen and Woodward,
namely a stable empirical pattern that the data give evidence for rather than a
single raw data series \cite{bogen1988saving}. A single study of one population, one
period or one experiment therefore does not make one.

\emph{Tier 3, behaviour.} The remaining components are hypotheses about how agents
respond to their own state and their surroundings, such as how households consume,
how firms invest, how people revise their opinions when they meet others, or how a
cell's rate of division depends on the oxygen it receives.
Where theory disagrees, the class allows several closures side by side, so that
training and out-of-sample tests choose between them, as in the method of multiple
working hypotheses \cite{chamberlin1890method}. These components are the
first to be revised when the model fails. Real simulators also contain
low-certainty simplifying closures held fixed in a given model version, such as
identical firms within an industry, fixed input proportions or minimal
labour-matching friction. A MADS separates these frozen simplifying rules from high-certainty Tier-0
invariants and Tier-1 records by recording them as explicit idealisations and
simplified entries in a versioned catalogue of model simplifications. When
forecasts miss, debugging inspects both trained Tier-3 weights and declared
simplifying rules instead of mistaking modelling shortcuts for immutable truths.

The ranking also fixes what each kind of evidence licenses. A constitutive proof
licenses a hard constraint, the record that sets a constraint a dated rule, and
invariance across regimes a held-out validation target or a declared soft penalty
in the training loss. An independent mechanistic ground licenses a Tier-3 rule
meant to produce the regularity, while the regularity itself stays outside the
equations. A good fit within the sample licenses a candidate and nothing more,
because a relation counts as structural only to the degree that it stays invariant
under the interventions one intends to study \cite{haavelmo1944probability,
woodward2003making, cartwright1989nature}. When the model fails, revision runs from Tier 3 towards Tier 1, with the
evidence demanded rising at each step. Tier 0 changes only when the quantities
themselves are redefined.

Differentiability turns the prior into something that can be audited. The
Jacobian of the scored outputs shows, at a given parameter state, which directions
the outputs respond to. A parameter that no defensible loss can reach is then
evidence about the prior, namely that the component may not be determined by this
data under the constraints of the fitting period. Such a parameter is recorded as that evidence rather
than pinned to a convenient value.

\emph{In DABS.} Tier 0 is the closed double-entry ledger, verified by an automated
double-entry accounting check that finds exact stock-flow balance with zero
balance-sheet discrepancies across untrained and trained French runs
(Section~\ref{sec:dabs}). Tier 1 holds dated institutional tables for the target
economy's tax rates, social contributions, minimum wages and input-output
coefficients. The French specification records 214 declared parameters and rules
with zero specification conflicts, while 12 remaining constants await dated
sources. Tier 2 separates soft regularities from held-out validation targets. Four
macroeconomic stylised facts stay strictly outside the training loss, namely
firm-size concentration, the Engel consumption-share gradient, non-performing
loan realism and price stability, and every one of the 33 trained models
reproduces all four at the 2019Q4 starting quarter. Tier 3 holds the behavioural
rules for hiring, wages, prices, production, investment, consumption, saving,
lending, repayment, default and the active monetary policy reaction function.

\subsection{Confined learning (C5)}\label{sec:confine}

Training in a MADS changes only the parameters of Tier-3 closures and quantities
of the initial state. This confinement is the second half of the structural prior,
since it states where gradients may act once the prior has stated what is fixed.
Three consequences follow. First, no parameter value can break a Tier-0 identity,
because the conserved transfers are computed from the decisions that the
parameters shape. Second, a failure of training stays readable. The recorded
gradients name the quantities that the loss cannot reach, and those quantities
have meanings in the domain. Third, each trained value keeps a named meaning, so
it can be compared with the Tier-2 targets and with evidence from outside the
fitting data. A learned correction added to the state, as in hybrid weather models
\cite{kochkov2024neuralgcm}, or a network trained under soft penalties need not
keep these three properties by construction.

Restricting gradients to Tier 3 protects fixed structure, yet it does not
guarantee that the remaining behavioural parameters are identified by the data. The DABS evidence above suggests a model that fits its forecasts with
values that the data barely constrain, and confinement does not change that. These
four discrete tiers govern structural permissions on the computation graph and do
not replace statistical regularisation. Inside the gradient-exposed Tier-3 space,
standard continuous priors such as the ridge penalty in Section~\ref{sec:methods}
still encode estimation uncertainty over behavioural parameters. Confinement
matters because historical forecast loss on sparse aggregate series is a gameable
proxy. Breaking Tier-0 conservation with an output corrector can lower historical
error while opening phantom balances that distort counterfactual policy design, an
effect we measure in Section~\ref{sec:results}. The
trained values of a MADS are therefore forecasting parameters until an invariance
test shows otherwise. In the main French calibration, the Tier-3 closures are hand-written rules whose
parameters are trained by gradients. A neural network can also augment or replace a behavioural rule that theory leaves
incomplete, staying at Tier 3 with inputs and outputs that have meanings in the
domain, as we test for household consumption in Section~\ref{sec:multistart}.

The last two characteristics can therefore be checked on the program itself. A
simulator has a ranked structural prior with confined learning when four
conditions hold. (1) Every quantity of the model is declared to one of the four
tiers, to the initial state, or to the numerical settings, such as surrogate
temperatures, which approximate the model rather than describe the system and are
fixed or follow a schedule set in advance. (2) Every Tier-0 identity holds, to rounding, for
every parameter value, which a property test over random parameter values can
verify. (3) Gradients reach only the parameters of Tier-3 closures and quantities
of the initial state. (4) No Tier-2 regularity is written into the step equations,
and any regularity placed in the loss as a soft penalty is declared in advance and
excluded from the held-out validation targets. The ranking of evidence above is the method by
which a modeller makes the declaration in (1). This definition ensures that every placement is explicit and mechanically
enforced, while leaving the scientific justification of each placement open to
debate.

\emph{In DABS.} All four conditions hold and are enforced mechanically in the JAX
implementation. Every model quantity is declared in the ontology table (214
entries with zero specification conflicts), satisfying condition (1). An automated
double-entry accounting check verifies every stock-flow identity to floating-point
rounding across untrained and trained parameter draws, recording zero stock-flow
violations and zero balance-sheet discrepancies to satisfy condition (2). A
pre-training configuration check blocks any run that attempts to differentiate
through smoothing temperatures or opening balance-sheet stocks, so gradients reach
only named Tier-3 behavioural parameters and condition (3) holds. The four Tier-2
validation regularities stay outside both the step equations and the training
loss, satisfying condition (4).

\subsection{Implementation in \texttt{mads-jax}}\label{sec:madsjax}

To make the four program conditions reusable infrastructure instead of bespoke
assertions on one economic model, we build \texttt{mads-jax}, a domain-general
JAX library \cite{bradbury2018jax} running in double precision. Enforcement spans
three stages that separate static build checks from pre- and post-training
numerical verification.
First, calling \texttt{onto.check()} runs finite checks on the declared ontology
before any code traces, verifying tier rules, double-entry balance from declared
flow coefficients alone and reference reachability. Second, building a model with
\texttt{m.build()} traces every phase through \texttt{jax.make\_jaxpr} on
abstract shapes and inspects the traced computation graph together with nested
sub-programs. This trace-time check refuses undeclared state reads, captured or
literal constant arrays, host callbacks, unowned outputs, mismatched shapes,
undeclared previous-step signal reads and uncompensated agent exits. At parameter
declaration, \texttt{m.param()} blocks gradients on Tier-1 institutions,
non-Tier-3 mechanisms and smooth surrogate temperatures. A user can unlock
temperatures only by passing \texttt{train\_temperatures=True}, which the audit
flags as a departure, while \texttt{BuiltModel.split()} partitions raw parameters
into gradient, search (gradient-free) and held sets.

Third, a fail-closed conserving compiler runs pre- and post-training verification
checks (Checks~1 to~4) before and after fitting. Check~1 verifies the three-way
Tier-1 split and requires explicit simplifying idealisations plus finite parameter
acceptance boxes for every Tier-3 mechanism. Check~2 property-tests Tier-0
residuals across random draws inside those boxes, while Check~3 certifies
reverse-mode gradients against finite differences and checks that discarded
conditional branches produce no spurious derivatives. After
fitting, Check~4 emits a certificate verifying Tier-2a and Tier-2b disjointness,
fixed-part swaps across measured Tier-1 bounds, box-scaled Jacobian rank and
monotonic domain completeness against a versioned catalogue of model
simplifications. This library supplies 30 named smooth surrogates (including the
compact cubic step \texttt{step\_cubic} in Figure~\ref{fig:madsjax-code}) with
stated kink biases, passes 574 unit and property tests and audits models
automatically against Table~\ref{tab:commitments}. Alongside a small stock-flow
consistent economy (where every financial flow updates a matching balance sheet)
where all six marks hold, \texttt{mads-jax} includes two compact non-economic
reference models. One models a 10,000-person epidemic over household and
workplace graphs with conserved compartments and a dated stay-at-home decree
(Figure~\ref{fig:madsjax-code}), while the other models bounded-confidence opinion
dynamics with an empty Tier-0 invariant set.

\begin{figure}[!htbp]
\noindent\rule{\textwidth}{0.6pt}
\vspace{-4pt}
{\scriptsize
\begin{verbatim}
onto = build_ontology()                 # Tier-0 conserved s+i+r; Tier-1 stay_at_home
m = Model(onto)                         # runs onto.check() before code traces
m.param("beta", 0.3, "positive", mechanism="transmission")
m.param("gamma", 0.1, "unit", mechanism="recovery")
m.param("tau", 0.1, "positive", temperature=True)  # held out of gradient set by C5

@m.implements("transmission", closure="threshold",
              reads=("people.s", "people.i", "rel.household", "rel.work",
                     "institution.stay_at_home"))
def infect(q, p):
    at_work = q.rel.work.push(q.people.i) * (1.0 - q.institution.stay_at_home)
    exposure = q.rel.household.push(q.people.i) + at_work
    risk = S.step_cubic("thr", p.beta * exposure, 0.5, p.tau)
    return {"infection": risk * q.people.s}

model = m.build()                       # jaxpr check: rejects undeclared reads/consts
# BuildError (C5):   m.param("tau", 0.1, "positive", temperature=True, train="gradient")
# BuildError (read): reading q.people.i when a phase declared only reads=("people.s",)
\end{verbatim}
}
\vspace{-6pt}
\noindent\rule{\textwidth}{0.6pt}
\caption{Enforcing the MADS contract in \texttt{mads-jax} on a 10,000-person
household-and-workplace epidemic reference model (with state view \texttt{q},
parameter bundle \texttt{p} and smooth-operator library \texttt{S}, here using the
compact cubic smooth step \texttt{step\_cubic}). Static ontology checks
(\texttt{onto.check()}), parameter confinement (\texttt{m.param()}) and abstract
computation-graph tracing via JAX's \texttt{jaxpr} intermediate representation
(\texttt{m.build()}) reject temperature training, Tier-1 parameter training,
undeclared reads, hidden constant arrays and host callbacks before compilation.}
\label{fig:madsjax-code}
\end{figure}

The first four characteristics are each established in one of the literatures
cited above, and the last two have partial precedents in the physical sciences
(Table~\ref{tab:commitments}). The class adds the ranking of the prior and the
conjunction of all six characteristics. To our knowledge, no published simulator
combines agents of several types, several kinds of relation and feedback through
aggregates with a ranked structural prior and confined learning in one
differentiable program, and DABS provides a first full instance. The two bodies of work cited
in the introduction have opposite strengths. The structured simulators aim at
realism but are fitted without gradients, so their cost limits how many parameters a calibration can fit. The differentiable agent-based models
have the gradients, hardware and learned components of deep learning but keep
little structure. A simulator with all six characteristics joins the two.

\begin{table}[!htbp]
\centering
\footnotesize
\begin{tabular}{@{}lccccccc@{}}
\toprule
System & C0 & C1 & C2 & C3 & C4 & C5 & MADS \\
\midrule
PINNs \cite{raissi2019pinn} & $\circ$ & -- & -- & -- & $\circ$ & -- & no \\
NeuralGCM \cite{kochkov2024neuralgcm} & $\circ$ & -- & -- & -- & $\circ$ & $\circ$ & no \\
Jaxley \cite{deistler2025jaxley} & $\circ$ & -- & -- & -- & $\circ$ & $\circ$ & no \\
GradABM \cite{chopra2023gradabm} & $\bullet$ & -- & -- & -- & -- & -- & no \\
AgentTorch \cite{chopra2023agenttorch} & $\bullet$ & -- & $\circ$ & -- & -- & -- & no \\
Macro ABMs \cite{poledna2023forecasting, wiese2024forecasting} & -- & $\bullet$ & $\bullet$ & $\bullet$ & $\circ$ & -- & no \\
DABS (this work) & $\bullet$ & $\bullet$ & $\bullet$ & $\bullet$ & $\bullet$ & $\bullet$ & yes \\
\bottomrule
\end{tabular}
\caption{Comparison of six MADS requirements across differentiable simulators and
multi-agent models ($\bullet$ satisfied, $\circ$ partial, -- absent). C0 denotes
differentiability through discrete decisions on the training path (continuous
physical simulators receive $\circ$ because they lack discrete agent choices), C1
multiple agent types and C2 typed relations. C3 denotes agent--aggregate feedback,
C4 a certainty-ranked structural prior and C5 confined learning. Physical
simulators encode known laws without ranking certainty tiers, whereas earlier
macroeconomic multi-agent (agent-based) models enforce accounting without
gradients. DABS satisfies all six requirements, keeping a closed Tier-0 ledger,
dated Tier-1 tables, held-out Tier-2 targets, active monetary feedback in downturn
policy design and strict C5 confinement excluding smooth approximation (surrogate)
temperatures.}
\label{tab:commitments}
\end{table}

\section{The DABS engine}\label{sec:dabs}

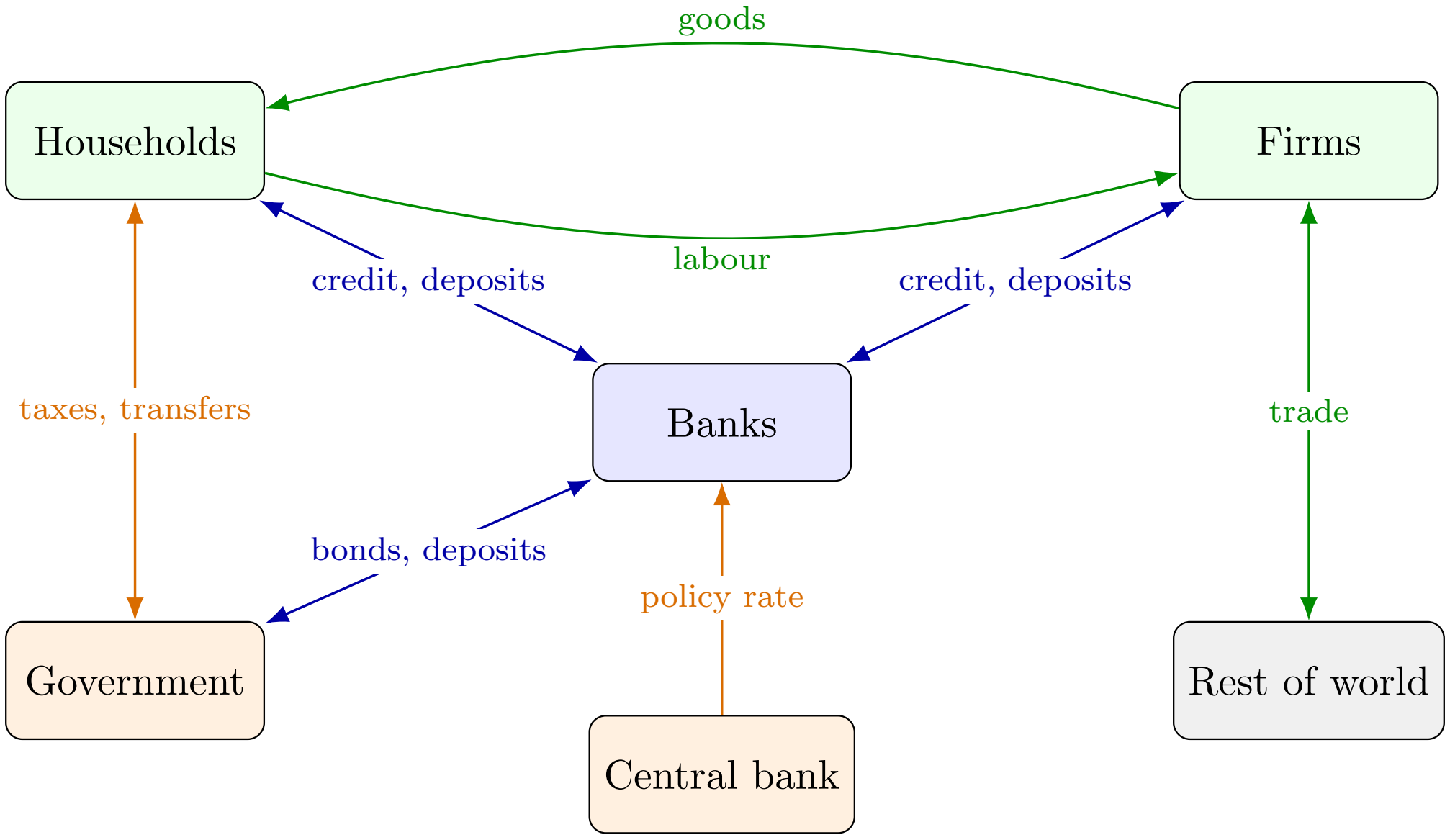
\begin{figure}[!htbp]
\centering
\resizebox{0.84\textwidth}{!}{%
\begin{tikzpicture}[>=Latex, font=\small,
  ag/.style={draw, rounded corners, align=center, minimum width=22mm, minimum height=10mm, inner sep=3.5pt},
  real/.style={->, semithick, green!55!black},
  fin/.style={->, semithick, blue!65!black},
  pol/.style={->, semithick, orange!85!black},
  el/.style={font=\scriptsize, inner sep=1.8pt, fill=white}]
\node[ag, fill=green!8] (HH) at (-5,2.4) {Households};
\node[ag, fill=green!8] (FI) at (5,2.4) {Firms};
\node[ag, fill=blue!10] (BK) at (0,0) {Banks};
\node[ag, fill=orange!12] (GV) at (-5,-2.2) {Government};
\node[ag, fill=orange!12] (CB) at (0,-3.0) {Central bank};
\node[ag, fill=gray!12] (RW) at (5,-2.2) {Rest of world};
\draw[real] (FI) to[bend right=14] node[el, above]{goods} (HH);
\draw[real] (HH) to[bend right=14] node[el, below]{labour} (FI);
\draw[real, <->] (RW) -- node[el]{trade} (FI);
\draw[fin, <->] (BK) -- node[el]{credit, deposits} (FI);
\draw[fin, <->] (BK) -- node[el]{credit, deposits} (HH);
\draw[fin, <->] (GV) -- node[el]{bonds, deposits} (BK);
\draw[pol] (CB) -- node[el]{policy rate} (BK);
\draw[pol, <->] (GV) -- node[el]{taxes, transfers} (HH);
\end{tikzpicture}}
\caption{DABS as a typed interaction graph. Six agent classes interact through
real flows (green), financial flows (blue) and policy or fiscal flows (orange),
with fiscal purchases of firm output and inter-industry intermediate inputs also
clearing through the conserved double-entry ledger.}
\label{fig:graph}
\end{figure}

The Differentiable Agent-Based Simulator (DABS) is a macro-micro economic engine
that represents an economy as a typed graph of heterogeneous agents coupled to an
aggregate layer (Figure~\ref{fig:graph}). This multi-sector design builds on the
data-driven macroeconomic agent-based models of Poledna et al.\
\cite{poledna2023forecasting} and Wiese et al.\ \cite{wiese2024forecasting}, which
serve as its intellectual predecessors for a quarterly economy of interacting
firms, households, banks and public sectors. We implement that setting in our own
way, using smooth market rules, a banking and sovereign-debt layer and a conserved
double-entry ledger built for gradient training. The engine separates its
conserved Tier-0 accounting core and quarterly step rules from data-supplied
Tier-1 institutional tables and opening balance sheets. That separation lets the
same architecture model economies across scales from sovereign or currency-union
countries to open sub-national economies such as cities.

\paragraph{French instantiation.} The empirical evaluation in this paper uses a
French national instantiation. This calibrated economy has 6,480 firms, 360 in
each of 18 industries, and 31,702 households, 2,882 in each of 11 income groups.
Beside them sit 34 banks seeded from a published bank panel, a government, a
central bank and a foreign sector.

In this French instantiation, heterogeneity lies mainly between industries and
income groups. Firms in an industry begin identical and keep one productivity,
one size and one offered wage. They can differ only through the bank each is
assigned to, because the random price shock the code provides is switched off in
every forecast and fitting run reported here. Households in an income group differ
only in scale. Each holds the group's wealth, deposits and debt multiplied by a
fixed factor from a lognormal grid whose spread is fixed by the assumption that
its standard deviation is 0.55 times its mean, the same in every run. The firms
and households therefore act as a fine grid over the 18 industries and 11 income
groups rather than as thousands of distinct agents. The market-share rule divides
an industry's demand equally among its firms.

\begin{figure}[!htbp]
\centering
\resizebox{\textwidth}{!}{%
\begin{tikzpicture}[>=Latex, font=\scriptsize, node distance=4.5mm and 4.5mm,
  p/.style={draw, rounded corners, fill=blue!6, align=center, inner sep=2.5pt,
            minimum height=8.5mm, minimum width=18mm},
  ar/.style={->, thick}]
\node[p] (p1) {1.\ exchange \&\\estimation};
\node[p, right=of p1] (p2) {2.\ targets};
\node[p, right=of p2] (p3) {3.\ labour};
\node[p, right=of p3] (p4) {4.\ production};
\node[p, right=of p4] (p5) {5.\ pricing};
\node[p, right=of p5] (p6) {6.\ monetary};
\node[p, right=of p6] (p7) {7.\ housing};
\node[p, below=11mm of p7] (p8) {8.\ credit};
\node[p, left=of p8] (p9) {9.\ goods \&\\trade};
\node[p, left=of p9] (p10) {10.\ balance\\sheets};
\node[p, left=of p10] (p11) {11.\ government};
\node[p, left=of p11] (p12) {12.\ insolvency};
\node[p, left=of p12] (p13) {13.\ capital};
\node[p, left=of p13, fill=orange!18] (p14) {14.\ aggregation};
\foreach \a/\b in {p1/p2,p2/p3,p3/p4,p4/p5,p5/p6,p6/p7} \draw[ar] (\a) -- (\b);
\draw[ar] (p7) -- (p8);
\foreach \a/\b in {p8/p9,p9/p10,p10/p11,p11/p12,p12/p13,p13/p14} \draw[ar] (\a) -- (\b);
\draw[->, thick, dashed] (p14) -- node[left, font=\scriptsize, align=center]{next\\quarter} (p1);
\end{tikzpicture}}
\caption{The step operator of DABS ($K = 14$ phases in Equation~\eqref{eq:step}).
Fourteen differentiable phases run in a fixed causal order. The closing
aggregation phase computes the aggregates that phase~1 of the next quarter reads.}
\label{fig:phases}
\end{figure}
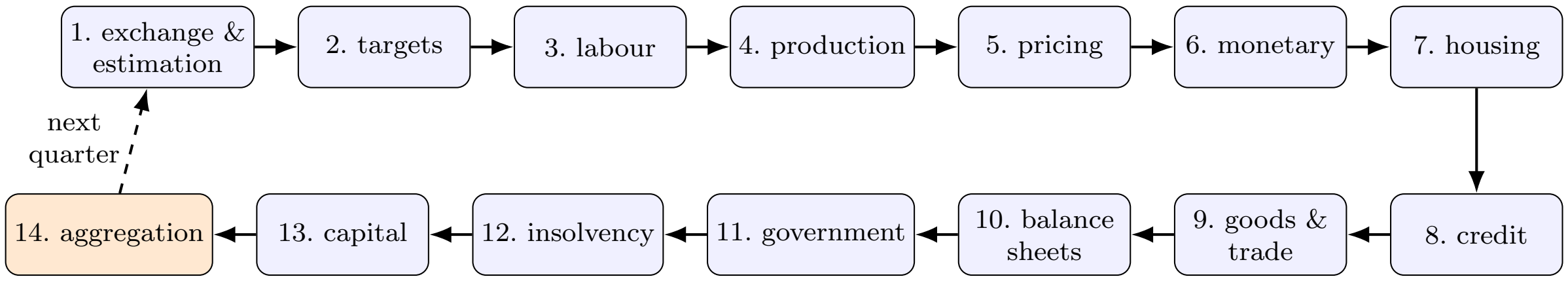

Each quarter the state passes through $K = 14$ differentiable phases in a fixed
causal order (Figure~\ref{fig:phases}, instantiating Equation~\eqref{eq:step}),
opening with phase~1 (exchange and expectation estimation from prior-quarter
aggregates) and closing with phase~14 (aggregation). Production is set by supply.
When buyers want more than firms supply, each buyer receives a fill rate, the
share of its order that is met, and output does not rise to meet the excess.
Discrete choices pass through the smooth surrogates defined in
Section~\ref{sec:c0}. Labour matching keeps a hard minimum, and the flow of new
home owners uses a straight-through estimator \cite{bengio2013estimating}, which
is exact in the simulation and smooth only in its gradient. That gradient is the
gradient of a smooth surrogate and carries approximation bias. The simulator is
written in JAX \cite{bradbury2018jax} in double precision and stores each agent
population as a compiled array, so each phase updates all agents of a type in one
vectorised operation on NVIDIA GH200 graphics processors.

\paragraph{Accounting.} Every payment is booked as a balanced double-entry posting
through a conserved flow ledger. A government account settles every receipt and
payment against government deposits and bonds, household money is backed by bank
deposits, and rest-of-world flows close on an explicit external account. An
automated double-entry accounting check verifies every posting and stock-flow
identity at the 2019Q4 French starting quarter across the untrained baseline and
four spaced trained parameter sets, recording zero stock-flow violations and zero
balance-sheet discrepancies.

\paragraph{Behavioural rules.} Agents decide hiring, wages, prices, production,
investment, consumption, saving, lending, repayment, default and monetary policy
by rules whose parameters set the strength of each response. Training changes only
named Tier-3 behavioural parameters, with all surrogate temperatures fixed and no
opening balance-sheet stocks trained (Section~\ref{sec:confine}).

\paragraph{Initial state.} Every simulation starts from a state that is data
driven. National accounts fix the aggregates, but many agent-level quantities are
not observed, among them inventories, firm deposits, offered wages and the split
of employment across industries. We fill these by proportional rules, so nothing
makes the state one that the model's own rules would produce, and the opening
quarters jump as agents react.

\paragraph{Simplifications.} Several simplifications bound what the French
forecasts reported here can reflect. Employment is set by vacancies in every
industry, so the matching friction is minimal. Every historical forecast run holds
the policy rate at its opening value, whereas the downturn policy exercise in
Section~\ref{sec:stress} optimises a dynamic rate path. Government demand stays at
its opening real level, indexed by expected inflation, production uses fixed input
proportions and imports keep a fixed opening share of domestic absorption (total
domestic spending). Finally, the French opening industry structure rests on three
cross-sections from 2014, of output, prices and labour compensation. The price
cross-section is one value repeated across the 18 industries. Under
Section~\ref{sec:prior}, every item in this list is a frozen Tier-3 simplifying
closure rather than a high-certainty Tier-0 invariant or Tier-1 record, and each
sits in the model's declared idealisation boundary when diagnosing forecast errors.

\section{Training and evaluation}\label{sec:methods}

\subsection{Training}

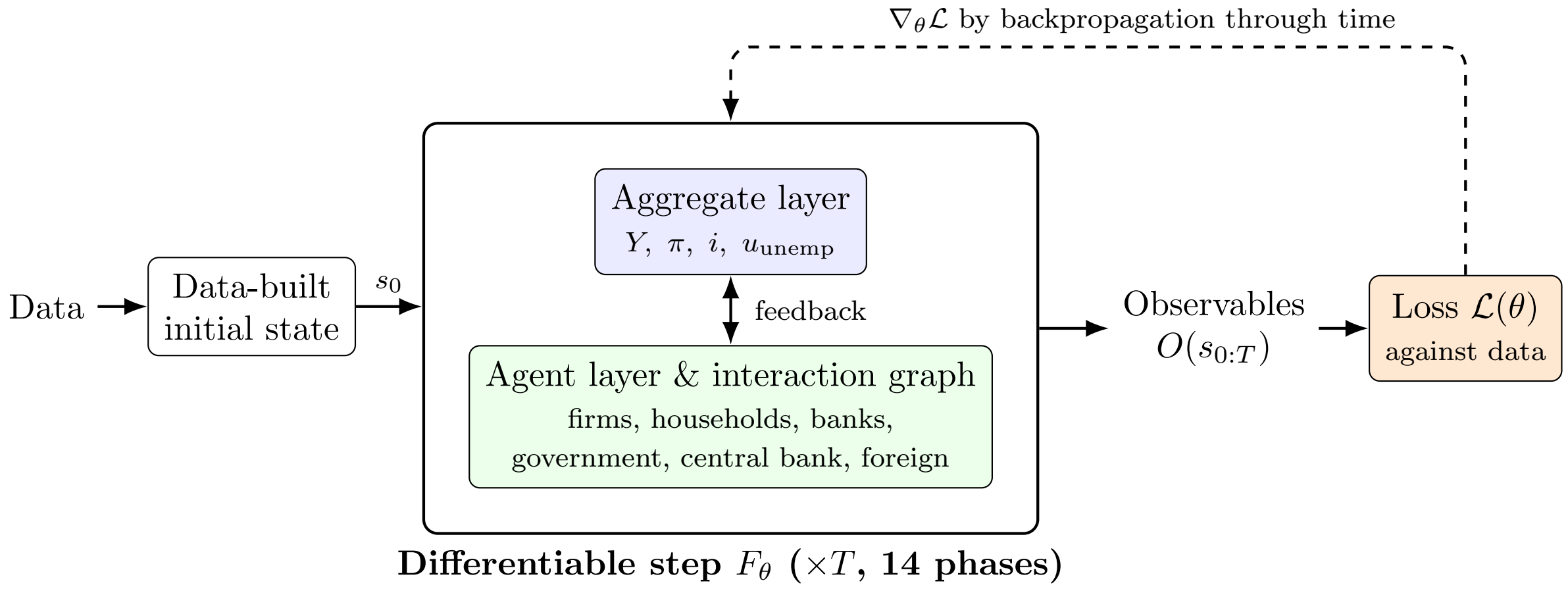
\begin{figure}[!htbp]
\centering
\resizebox{\textwidth}{!}{%
\begin{tikzpicture}[>=Latex, font=\small,
  blk/.style={draw, rounded corners=3pt, align=center, inner sep=4.5pt},
  io/.style={align=center},
  ar/.style={->, thick}]
\node[io] (data) {Data};
\node[blk, right=5mm of data] (init) {Data-built\\initial state};
\node[blk, fill=blue!8] (macro) at ([xshift=48mm, yshift=8.5mm]init.center) {Aggregate layer\\\scriptsize $Y,\ \pi,\ i,\ u_{\mathrm{unemp}}$};
\node[blk, fill=green!8, below=7mm of macro] (agents) {Agent layer \& interaction graph\\\scriptsize firms, households, banks,\\[-1pt]\scriptsize government, central bank, foreign};
\draw[<->, thick] (macro) -- node[right=1mm, font=\scriptsize]{feedback} (agents);
\node[draw, thick, rounded corners=4pt, fit=(macro)(agents), inner sep=4.5mm,
  label={[font=\small\bfseries]below:Differentiable step $F_\theta$ ($\times T$, 14 phases)}] (step) {};
\node[io, right=7mm of step] (obs) {Observables\\$O(s_{0:T})$};
\node[blk, fill=orange!18, right=5mm of obs] (loss) {Loss $\mathcal{L}(\theta)$\\\scriptsize against data};
\draw[ar] (data) -- (init);
\draw[ar] (init.east) -- node[above, font=\scriptsize]{$s_0$} (init.east -| step.west);
\draw[ar] (step.east |- obs.west) -- (obs);
\draw[ar] (obs) -- (loss);
\coordinate (fb) at ([yshift=7.5mm]step.north);
\draw[->, dashed, thick, rounded corners=2mm] (loss.north) |- (fb)
  node[above, pos=0.72, font=\scriptsize]{$\nabla_\theta\mathcal{L}$ by backpropagation through time}
  -- (step.north);
\end{tikzpicture}}
\caption{End-to-end training of a multi-agent differentiable simulator. A
data-built initial state $s_0$ enters the differentiable step operator $F_\theta$
(Equation~\eqref{eq:step}), advancing agents and aggregates (output $Y$, inflation
$\pi$, policy rate $i$, unemployment $u_{\mathrm{unemp}}$) together across $T$
steps of 14 phases to produce observables $O(s_{0:T})$. Exact parameter gradients of the forecast-error objective $\mathcal{L}(\theta)$
flow backward through the unrolled trajectory to Tier-3 behavioural rules by
backward (reverse-mode) automatic differentiation.}
\label{fig:arch}
\end{figure}

We train DABS by fitting its four-quarter forecasts across expanding historical
starting quarters (from 2003Q2 growth rates built off the 2003Q1 opening quarter),
referred to below as forecast dates or origins (Figure~\ref{fig:arch}). At each
training date, the model is rebuilt from data up to the previous quarter and
simulates four quarters ahead with no data fed back. Every realised four-quarter
training target ends strictly prior to the annual re-estimation (refit) quarter to
prevent horizon-overlap leakage. The targets are quarterly log growth rates
$y^{(m)}_{o,h} = \ln\bigl(X^{(m)}_{o+h}/X^{(m)}_{o+h-1}\bigr)$ of real output and
real household consumption across horizons $h \in \{1,2,3,4\}$. The training
objective sums squared forecast errors across dates, targets and horizons. Each
squared error is divided by the mean squared error of an expanding first-order
autoregression, AR(1), for that target.

\paragraph{Trained parameters.} To mimic real-time forecasting without using
future information, we estimate the model through annual rolling refits. In each
annual rolling refit, we re-estimate the behavioural parameters once a year using
strictly past quarters, then hold them fixed to forecast the four unseen quarters
ahead (Section~\ref{sec:evaluation}). Training moves 84 behavioural values in 16
parameter groups (spanning firm demand, inventory and price adjustment speeds,
investment, household consumption and habit persistence, and credit repayment)
across the full 2012Q1 to 2019Q1 refits. Earlier refits train 40 values in 6
groups (2008Q1 to 2010Q1) and 81 values in 13 groups (2011Q1), selected by
pre-registered curvature screening (retaining parameters with non-negligible local
loss curvature). All smooth surrogate temperatures stay fixed outside training,
and zero opening balance-sheet stocks are trained (Section~\ref{sec:confine}).

\paragraph{Perturbed parameter sets.} Because local gradient optimisation can
depend on where it begins, we test every annual refit from 33 starting parameter
sets (each called a start) rather than one. Start 0 uses the hand-calibrated
baseline written in the source code from expert judgement. Starts 1 to 32 multiply
each nonzero baseline value independently by $e^{z}$, with $z$ drawn uniformly on
$(-\ln 2, \ln 2)$, placing every perturbed starting value within a factor of two
of the baseline. Bounded parameters have their odds multiplied so no draw clips
against a wall, and zero baselines remain zero.

\paragraph{Optimiser.} To optimise across parameters on different scales, each run
minimises a ridge-penalised nonlinear least-squares objective over an
unconstrained vector $\eta \in \mathbb{R}^{84}$ around its own start $\theta_{0}$,
\begin{equation}\label{eq:train-loss}
F(\eta) = \sum_{o \in \mathcal{O}_{\mathrm{train}}} w_{o}\,\bigl\lVert r_{o}\bigl(\theta(\eta)\bigr)\bigr\rVert_{2}^{2} + \lambda \lVert \eta \rVert_{2}^{2}, \qquad \lambda = 9.2.
\end{equation}
Here $r_{o}(\theta) \in \mathbb{R}^{8}$ holds the eight AR(1)-normalised
four-quarter forecast residuals from forecast date $o$, and $w_{o}$ is its weight.
The coordinate map $\theta(\eta)$ moves unbounded positive entries multiplicatively
($\theta_{j} = \theta_{0,j} e^{\eta_{j}}$). Upper-bounded entries map smoothly
into $(0, B_{j})$ matching $\theta_{0,j}$ at $\eta_{j}=0$, and zero-baseline
entries move additively by $0.01\eta_{j}$. The fixed proximal penalty
$9.2\lVert \eta \rVert_{2}^{2}$ anchors each fit gently to its start $\theta_{0}$
inside Tier~3. Its weight per forecast date falls naturally as the expanding span
of past quarters grows. We minimise Equation~\eqref{eq:train-loss} with
Levenberg--Marquardt \cite{marquardt1963algorithm} in JAX \cite{bradbury2018jax}
on NVIDIA GH200 GPUs, computing exact per-date Jacobians $J$ by reverse-mode
automatic differentiation \cite{baydin2018automatic}. Each step solves the damped
normal equations
$\bigl(J^{\top} J + \lambda I + \mu \operatorname{diag}(J^{\top} J + 10^{-12})\bigr)\Delta \eta = -(J^{\top} r + \lambda \eta)$.
It caps Euclidean step length at $\lVert \Delta \eta \rVert_{2} \le 0.3$ and
accepts a step only when $F(\eta)$ falls. Damping divides by 3 on acceptance and
multiplies by 4 on rejection. A run stops when two consecutive accepted steps each
lower $F(\eta)$ by less than $10^{-4}$ of its value, or halts after twelve
consecutive rejected trials.

\subsection{Evaluation}\label{sec:evaluation}

\paragraph{Splits.} We evaluate DABS through 12 annual rolling refits from 2008Q1
to 2019Q1, adding one year of historical training quarters at each step and
scoring out-of-sample forecasts over the four unseen quarters of that year.
Together, the 12 refits produce 396 individual fits (33 starts per refit) and
score all 48 historical forecast dates from 2008Q1 to 2019Q4. We also report
results separately across the earlier regime (2008Q1 to 2014Q4, 28 dates) and the
later regime (2015Q1 to 2019Q4, 20 dates).

\paragraph{Targets.} Both real output growth and real household consumption growth
are simulated and scored across all four quarterly horizons (quarters one to four)
directly from the model's endogenous national accounts. DABS computes
first-quarter consumption growth relative to the opening-quarter consumption
level, so all eight scored forecasts per forecast date carry live gradients.
Historical evaluations use currently published national accounts data.

\paragraph{Comparison and intervals.} The untrained ensemble averages forecasts
across the 33 initial parameter sets, and the trained ensemble averages forecasts
across the 33 trained models. For aggregate out-of-sample scoring across held-out
forecast dates (Table~\ref{tab:multistart}, Panel~A), we evaluate mean squared
forecast error in squared percentage points directly across all valid
origin-horizon forecast cells inside each test period. In Panel~B, we also report
series-level root-mean-square error ratios relative to an expanding first-order
autoregression. Training succeeds when the trained ensemble's mean squared
forecast error lies below the untrained ensemble's, with the upper bound of a
two-sided 90 per cent interval (equivalent to a one-sided 5 per cent improvement
test) below zero. Every interval computes forecast-origin differences over $n \in \{48, 28, 20\}$
dates and uses the larger of the plain and Newey--West standard errors
\cite{newey1987simple, diebold1995comparing}. The Newey--West estimate uses
Bartlett weights up to lag three (matching the three-quarter overlap of
four-quarter forecasts) with $t$ critical values on $n - 1$ degrees of freedom.

\paragraph{Comparison model.} We compare calibration cost and runtime against the
macroeconomic agent-based model of Wiese et al.\ \cite{wiese2024forecasting}.
Their procedure calibrates seven parameters without gradients by neural posterior
estimation, combining four continuous parameters with three binary switches that
form eight discrete settings. Each binary setting uses $10^{6}$ forward
simulations and a masked autoregressive flow, totalling $8 \times 10^{6}$
simulations. To separate algorithmic gains from graphics hardware, we benchmark
both DABS and the public code of Wiese et al.\ at full French scale (1,000
households per agent and multiple firms per industry) on the same dual-socket
server. That server pairs two 48-core Intel Xeon Platinum 8558 central processing
units (CPUs, 96 physical cores at 700 watts combined thermal design power) with
one 700-watt NVIDIA H200 GPU. We time DABS both on the GPU and on the 96 CPU cores
alone, while running Wiese et al.\ at its empirical peak on that server. Across
both processor and graphics hardware, we record steady-state simulation throughput
alongside neural density-estimator training time (Table~\ref{tab:comparison}).

\section{Results}\label{sec:results}

We evaluate DABS on French national accounts across three practical tests. These
tests measure derivative cost and scaling (Section~\ref{sec:compute}), unseen-data
forecasting, calibration speed, accounting confinement and a neural consumption
rule (Section~\ref{sec:multistart}), and dynamic policy design, forecast-interval
calibration and reverse stress testing (Section~\ref{sec:stress}). To check
whether gradient training improves real forecasts rather than overfitting history,
we run an expanding-window backtest from 2008 to 2019. Each year we re-estimate 84
behavioural parameters strictly on past data from 33 perturbed initialisations and
score four-quarter-ahead GDP and consumption forecasts on the unseen year ahead
(48 quarterly forecast dates).

Three main findings emerge. First, reverse-mode differentiation cuts calibration
time by two to three orders of magnitude against a gradient-free economic
benchmark on identical processor silicon, and gradients remain accurate only when
discrete thresholds are smoothed. Second, training lowers mean squared forecast
error across every historical period and beats vector autoregression and recurrent
neural baselines overall. During the 2008 to 2014 crisis, trained DABS also
records the lowest GDP forecast error of any tested model while keeping
double-entry accounting exact and reproducing four stylised facts. Third, direct
gradients optimise an eight-quarter downturn policy-rate path in seconds and solve
an 18-industry reverse stress test. Lifting accounting confinement distorts
counterfactual policy choices, while conformal calibration (a post-hoc
residual-margin method) repairs underdispersed forecast intervals.

\subsection{Derivative cost}\label{sec:compute}

We first ask how much exact multi-parameter gradients cost relative to forward
simulation, whether smooth surrogates are necessary for gradient accuracy, and
whether gradient optimisation outperforms global search at equal wall time. On one
NVIDIA GH200 graphics processor, computing exact derivatives across all 84
trained parameters costs less than three forward simulations. Using the 2008Q3
forecast date as our single-date benchmark, one four-quarter rollout of all 38,219
French agents takes 9.97 milliseconds. Computing the scalar training loss and its
84-parameter gradient (16 parameter groups) takes 25.45 milliseconds, or 2.55
simulations.

Computing an $m$-output Jacobian in reverse mode requires $m$ vector--Jacobian
products, so reverse mode beats forward-mode differentiation whenever
$m \ll p$ (here $m = 8$ scored outputs across $p = 84$ parameters)
\cite{baydin2018automatic}. On one GH200 graphics processor, JAX shares one
forward trace and batches all eight cotangent passes in parallel, adding only 2.49
milliseconds over a single scalar gradient to reach 27.94 milliseconds (2.80
simulations). Because one-sided finite differences require 85 simulations and
central differences require twice as many, batched reverse mode returns the full
Jacobian 30.3 times faster with zero step-size error. On four threads of the Grace host processor, where parallel capacity saturates,
one four-quarter rollout takes 18.10 milliseconds and the scalar gradient takes
51.34 milliseconds (2.84 simulations). On those four threads, the eight-output
Jacobian rises to 172.17 milliseconds (9.51 simulations, still 8.94 times faster
than one-sided finite differences).

Single-rollout speed remains far faster than the interpreted benchmark on
identical silicon as well. Over a longer 88-quarter horizon, one forward
simulation takes 0.205 seconds on one GH200 graphics processor. On our shared
comparison server, that 88-quarter rollout takes 0.228 seconds on one H200
graphics processor and 1.072 seconds on a single Xeon core. On that same single
core, the macroeconomic agent-based model of Wiese et al.\
\cite{wiese2024forecasting} takes 39.84 seconds (median, 41.38 seconds mean),
making DABS 37.2 times faster on identical processor silicon.

Direct checks against central finite differences (step $10^{-5}$ in parameter
coordinates) on the 2019Q1 refit confirm both accuracy and the need for smooth
surrogates. Across all 58 historical training dates and all 84 parameters of that
loss, reverse-mode gradients match central differences to six significant digits
before and after training. Cosine alignment reaches 1.00000000 with 84 of 84 signs
matching, while median relative error sits at $2.33 \times 10^{-6}$ untrained and
$1.44 \times 10^{-6}$ trained. Reverse mode also runs 137 times faster on that
58-date loss (0.21 against 28.27 seconds). Restoring exact hard floors and step
functions in the forward pass breaks that agreement sharply. One parameter sits on
a flat zero-gradient plateau under hard thresholds, leaving 83 active parameters
with nonzero gradients, and across them cosine alignment collapses to 0.1804
before training and 0.1877 after training (41 and 36 sign flips). That collapse
shows directly why the training path requires smooth surrogates for discrete
decisions (Section~\ref{sec:c0}).

To test whether inexpensive derivatives outperform global search in 84 dimensions,
we benchmark gradient optimisation against the covariance matrix adaptation
evolution strategy (CMA-ES) \cite{hansen2001cmaes} on the same penalised training
loss and the same GH200 GPU. From each of the 33 initial parameter sets of the
2019Q1 refit, we run CMA-ES with its default population of 17, an initial step of
0.1 and one fixed seed. Matching each run's gradient-fit wall time (median 175.0 seconds, 48 to 56
generations), zero of 33 CMA-ES runs reached the gradient fit's training loss.
They trailed by 1.64 to 20.57 per cent (median 14.67 per cent higher loss). At three times that wall time (145 to 169 generations), 29 of 33 runs still
trailed the gradient fit (median 7.30 per cent higher loss) while 4 surpassed it.

Continuing the first five runs to ten times the gradient-fit wall time (517 to 557
generations) let global search escape the local Levenberg--Marquardt basin on 4 of
5 runs. Those four runs reached 3.70 to 5.56 per cent lower training loss (median
4.07 per cent lower), while run 4 still trailed by 5.96 per cent. Gradient fitting
therefore dominates derivative-free search at equal and triple budgets in 84
dimensions, while global search overtakes the local basin only after an
order-of-magnitude longer budget. This test measures training loss rather than
out-of-sample forecast accuracy and holds for these settings and this seed only.

\begin{figure}[!htbp]
\centering
\includegraphics[width=\textwidth]{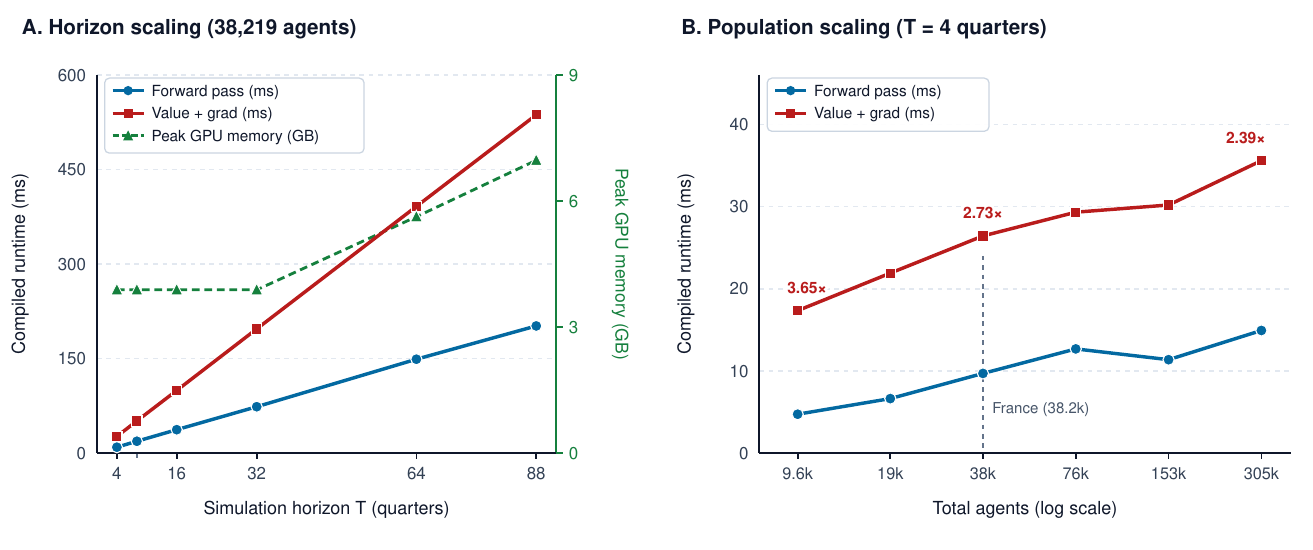}
\caption{Compiled forward runtime, backward (reverse-mode) gradient runtime and
peak memory of DABS on one NVIDIA GH200 graphics processor. Panel~A varies
simulation length from 4 to 88 quarters at 38,219 French agents, showing linear
runtime scaling and a steady 2.63 to 2.79 times gradient-to-forward ratio. Panel~B
scales firms and households 32-fold from 9,577 to 305,493 total agents at four
quarters, raising gradient runtime by only 2.05 times (value-plus-gradient to
forward ratios annotated above the gradient curve).}
\label{fig:sim-scaling}
\end{figure}

\paragraph{Scaling with horizon and agent population.} To measure how reverse-mode
cost grows with simulation length and population size, we benchmark compiled
forward runs, scalar gradients and peak graphics-card memory on one GH200 graphics
processor (Figure~\ref{fig:sim-scaling}). At the French population of 38,219
agents, forward runtime scales linearly from 9.48 milliseconds at 4 quarters to
201.80 milliseconds at 88 quarters. Across those horizons, reverse-mode gradient
cost stays between 2.63 and 2.79 times the forward pass (26.44 to 536.82
milliseconds), with peak memory of 6.97 gigabytes and every derivative finite. We next scale firm and household counts 32-fold at a four-quarter horizon while
holding the 34 banks and 3 macro institutions fixed. Total population grows from
9,577 agents (0.25$\times$ baseline) to 305,493 agents (8$\times$ baseline firms
and households, comprising 51,840 firms and 253,616 households). That 32-fold
population jump raises reverse-mode gradient runtime by only 2.05 times, from
17.33 to 35.58 milliseconds (2.39 times the forward pass at 305,493 agents).
Because the simulator updates agents in vectorised batches on the graphics
processor, growing the population by an order of magnitude adds modest marginal
gradient cost.

\subsection{Training gains}\label{sec:multistart}

To test whether gradient training improves genuine out-of-sample forecasts rather
than overfitting historical noise, we run 12 annual expanding-window refits from
2008Q1 to 2019Q1 (Table~\ref{tab:multistart}). Each annual refit trains strictly
on quarters prior to that year and scores four-quarter-ahead GDP and consumption
growth forecasts on the unseen year ahead. Together, these 12 refits cover 48
held-out quarterly forecast dates from 2008Q1 to 2019Q4. Every refit launches from
33 parameter sets, combining the hand-calibrated baseline (start 0) with 32
perturbed initialisations drawn within a factor of two around it. All smooth
surrogate temperatures remain fixed and zero opening balance-sheet stocks are
trained. Across all 396 fits, 376 converge (94.9 per cent) and zero fail, using
12.2 hours of compute in total across 36 GH200 graphics processors.

Gradient training reliably lowers forecast error relative to the untrained
ensemble across the full 12-year test set and across both sub-periods. In
Table~\ref{tab:multistart} Panel~A, we score aggregate accuracy by mean squared
forecast error in squared percentage points directly across all valid
origin-horizon forecast cells inside each test period. Later refits have slightly fewer converged runs (29 to 31 against 31 to 33
earlier) and truncated horizons past 2019Q4. The full-period mean therefore
reflects exact cell-level averaging rather than an unweighted 28-to-20 average of
the two sub-period means. Across all
48 held-out forecast dates from 2008Q1 to 2019Q4, training lowers mean squared
forecast error by 0.0545 squared percentage points, from 0.4122 untrained to
0.3577 trained. That drop is a 13.2 per cent reduction (two-sided 90 per cent
interval $[-0.0804, -0.0287]$), improving forecasts on 32 of 48 dates and on every
one of the 33 individual initialisations. Panel~B reports root-mean-square error
ratios relative to an expanding first-order autoregression, AR(1), where values
below 1.0 beat the AR(1) benchmark. On that metric, training cuts real GDP growth
error from 1.062 to 1.016 and cuts quarterly consumption growth error across
quarters one to four from 1.225 to 1.052.

Splitting the test set into the turbulent crisis era and the quieter post-crisis
expansion clarifies where the model excels. Over 2008Q1 to 2014Q4 (28 forecast
dates), training cuts mean squared forecast error by 0.0369 squared percentage
points, from 0.4363 to 0.3993 (8.5 per cent reduction, 90 per cent interval
$[-0.0715, -0.0024]$). That crisis-era gain holds on 19 of 28 dates and all 33 initialisations. It beats
the AR(1) benchmark on real GDP growth (0.918 against 0.938 untrained) and matches
it on consumption growth (1.002 against 1.146 untrained).

During the calmer 2015Q1 to 2019Q4 stretch (20 forecast dates), training delivers
an even larger gain over the untrained ensemble. Mean squared error drops by
0.0925 squared percentage points, from 0.3604 to 0.2679 (a 25.7 per cent
reduction, $[-0.1199, -0.0650]$). That later period brings wins on 13 of 20 dates
and 29 of 33 initialisations, lowering GDP ratio error from 1.972 to 1.773 and
consumption ratio error from 1.613 to 1.308. Absolute ratios relative to a simple
AR(1) sit higher during those quiet years because aggregate quarterly volatility
was unusually small.

Independent checks confirm that training keeps accounting exact and preserves
macroeconomic realism without placing stylised facts inside the training loss.
Double-entry identities hold by construction across parameter values, so our
automated accounting audit verifies the 2019Q4 starting quarter on baseline start
0 and four spaced trained runs (starts 0, 1, 10 and 20). Every checked run
records zero stock-flow violations and zero balance-sheet discrepancies. Outside
the training loss, every one of the 33 trained models reproduces all four held-out
Tier-2 stylised facts. The largest 20 per cent of active firms produce a mean
65.74 per cent of output (reflecting inter-industry size dispersion across the 18
industries, because firms within each industry begin identical in
Section~\ref{sec:dabs}). Bottom-quintile households exhibit a higher average
propensity to consume out of income than top-quintile households (mean 0.7274
against 0.7142, a modest 1.32 percentage point qualitative sign gradient). All 33
runs converge to nearly identical peak non-performing loan ratios, giving a mean
and maximum of 2.52 per cent (inside the 0 to 15 per cent range), and consumer
prices stay positive and stable.

Two qualifications bound these validation results. First, all 48 historical
forecast dates use currently published national accounts rather than real-time
data vintages (the unrevised figures available when each forecast would have been
made). Second, because aggregate macro series constrain only a small subspace of
the 84 parameters, the fitted values remain forecasting parameters rather than
identified structural estimates (Sections~\ref{sec:prior} and~\ref{sec:confine}).

\paragraph{Forecast baselines.} Next we ask how trained DABS compares against
standard macroeconomic and neural forecasting baselines on the same 48 unseen
French dates (Table~\ref{tab:multistart}, Panel~B). Trained DABS achieves the
lowest real GDP growth error of any model during the 2008 to 2014 crisis at 0.918.
Over those 28 crisis dates, trained DABS beats a three-equation New Keynesian
dynamic stochastic general equilibrium model (NK-DSGE, 0.934) and the AR(1)
benchmark (1.000). It also beats a five-variable VAR(1) (1.063) and a 10-seed
gated recurrent neural network (GRU-RNN, 1.092). The five-variable vector
autoregressions model real GDP growth, consumption growth, gross fixed capital
formation growth, consumer price inflation and quarterly unemployment-rate change.
The NK-DSGE is solved by Blanchard--Kahn linear rational-expectations
decomposition \cite{blanchard1980solution, gali2015monetary} and estimated by
rolling Kalman-filter maximum likelihood, linking consumption to output through an
autoregressive consumption--output relation ($c_{t} = \psi_{c} y_{t} + z_{c,t}$).
The GRU-RNN uses 16 hidden units refitted annually. On crisis consumption growth,
trained DABS matches the NK-DSGE (1.002 against 1.003).

Across the full 2008Q1 to 2019Q4 sample, trained DABS beats the VAR(1) on output
growth (1.016 against 1.059). It also beats a ridge-shrunk VAR(2) on both series
(1.288 output, 1.170 consumption, omitted from Table~\ref{tab:multistart} for
compactness).
It also beats the GRU-RNN on both series (1.246 output, 1.271 consumption), while
the parsimonious NK-DSGE leads full-window output at 0.950 (1.001 on consumption).
During the quiet 2015Q1 to 2019Q4 expansion, linear models lead overall while DABS
continues to beat the GRU-RNN on both output (1.773 against 1.922) and consumption
(1.308 against 1.378). For the gradient-free agent-based benchmark of Wiese et al.\
\cite{wiese2024forecasting}, their main table reports 38-country medians over
2013Q1 to 2017Q4 rather than France-specific ratios. In their country appendix
(Table D.25, root-mean-square error of current-price GDP growth over 2013Q1 to
2017Q4), France is one of five of 38 countries where neural posterior calibration
trails Poledna et al.\ \cite{poledna2023forecasting} at every horizon, performing
3 per cent worse at one quarter and 35 per cent worse at one year.

\begin{table}[!htbp]
\centering
\footnotesize
\setlength{\tabcolsep}{3.2pt}
\begin{tabularx}{\textwidth}{@{}lcc>{\centering\arraybackslash}Xcc@{}}
\toprule
\multicolumn{6}{@{}l}{\emph{A. DABS mean squared forecast error (pp$^2$), trained minus untrained [90\% CI]}} \\
Window (forecast dates) & Untr. & Trained & Error diff [90\% CI] & Date wins & Run wins \\
\midrule
Full, 2008Q1--2019Q4 (48) & 0.4122 & 0.3577 & $-0.0545$ [$-0.0804$, $-0.0287$] & 32 / 48 & 33 / 33 \\
Early, 2008Q1--2014Q4 (28) & 0.4363 & 0.3993 & $-0.0369$ [$-0.0715$, $-0.0024$] & 19 / 28 & 33 / 33 \\
Late, 2015Q1--2019Q4 (20) & 0.3604 & 0.2679 & $-0.0925$ [$-0.1199$, $-0.0650$] & 13 / 20 & 29 / 33 \\
\bottomrule
\end{tabularx}

\vspace{5pt}
\begin{tabularx}{\textwidth}{@{}ll>{\centering\arraybackslash}X>{\centering\arraybackslash}X>{\centering\arraybackslash}X>{\centering\arraybackslash}X>{\centering\arraybackslash}X@{}}
\toprule
\multicolumn{7}{@{}l}{\emph{B. Out-of-sample RMSE ratio to expanding AR(1) (quarterly growth across Q1--Q4)}} \\
Window (forecast dates) & Series & Untr.\ DABS & Trained DABS & VAR(1) & GRU-RNN & NK-DSGE \\
\midrule
2008Q1--2019Q4 (48) & Output & 1.062 & 1.016 & 1.059 & 1.246 & \textbf{0.950} \\
2008Q1--2019Q4 (48) & Consumption & 1.225 & 1.052 & 1.043 & 1.271 & \textbf{1.001} \\
\addlinespace[3pt]
2008Q1--2014Q4 (28) & Output & 0.938 & \textbf{0.918} & 1.063 & 1.092 & 0.934 \\
2008Q1--2014Q4 (28) & Consumption & 1.146 & \textbf{1.002} & 1.051 & 1.235 & 1.003 \\
\addlinespace[3pt]
2015Q1--2019Q4 (20) & Output & 1.972 & 1.773 & \textbf{1.035} & 1.922 & 1.037 \\
2015Q1--2019Q4 (20) & Consumption & 1.613 & 1.308 & 1.018 & 1.378 & \textbf{0.995} \\
\bottomrule
\end{tabularx}
\caption{Expanding-window forecast validation on unseen French quarters across 12
annual re-estimations (refits, 2008Q1--2019Q1, 48 forecast dates, 396 fits in 12.2
GH200 hours, 376 converged). Panel~A reports untrained and trained ensemble mean squared forecast error
(pp$^2$) and their difference with 90 per cent Newey--West confidence intervals
\cite{newey1987simple}. Each test period is averaged directly over its valid
forecast cells, and overall error falls 13.2 per cent. Panel~B reports
root-mean-square error (RMSE) ratios relative to an expanding AR(1), with bold
marking the lowest ratio per row and a ridge-shrunk VAR(2) reported in text. Trained DABS
beats VAR(1) and GRU-RNN overall and leads all models on 2008--2014 GDP growth.}
\label{tab:multistart}
\end{table}

\paragraph{Calibration speed against Wiese et al.}\label{sec:speed}
To isolate how much of our speed advantage comes from algorithms rather than
graphics hardware, we benchmark DABS and the public code of Wiese et al.\
\cite{wiese2024forecasting} on one isolated dual-socket server
(Table~\ref{tab:comparison}). The server carries 96 physical Intel Xeon Platinum
8558 cores (700 watts combined thermal design power) and one power-matched NVIDIA
H200 graphics processor (700 watts).

At full paper scale for France (1,000 households per agent, multiple firms per
industry, 12-quarter calibration horizon), Wiese et al.\ fit seven parameters
across eight binary-switch settings. Each setting runs $10^{6}$ simulations plus a
masked autoregressive flow. Their public code peaks on all 96 physical cores at
6.90 draws per second, and flow training runs 6.41 times faster on 32 Xeon threads
than on the H200 because of small-kernel launch overhead. Running their published recipe on 96 cores takes 41.2 hours (40.3 hours of
simulation plus 0.95 hours of flow training, 3,955 core-hours) for one binary
setting. Across all eight settings it requires 329.6 hours (13.7 days, 31,644
core-hours). Even a reduced 20,000-draw baseline
takes 49.7 minutes on 96 cores.

On the exact same 96 physical processor cores with zero graphics hardware, DABS
calibrates 84 parameters across 58 historical training dates (232 simulated
quarters per evaluation) while matching its graphics-processor optimiser
trajectories identically across all five overlapping runs. Running six
initialisations concurrently across the 96 cores takes 28.5 minutes in total (4.76
minutes effective per run) and finishes all 33 runs in 2.80 hours (269 core-hours).
On identical processor silicon alone, DABS therefore calibrates 520 to 4,159 times
faster per run than Wiese et al.\ across their one to eight binary-switch settings
(14.7 to 118 times faster across all 33 runs).

Moving DABS to the power-matched 700-watt H200 graphics processor adds a further
hardware boost of 4.79 to 5.27 times. Post-compilation runtime falls to 0.90
minutes (54.1 seconds) per run, against 6.25 minutes for the first run including
one-time JAX compilation, finishing all 33 runs serially in 35.1 minutes (0.59
hours). At matched 700-watt power, DABS runs 2,741 to 21,924 times faster per
compiled run (395 to 3,164 times on the first run) and 70.4 to 564 times faster
across all 33 runs. Most of the total advantage therefore comes from compiled
vectorisation and exact gradients rather than graphics hardware alone.
Table~\ref{tab:comparison} also records a 64-core processor check, and across the
full 12-refit campaign on Isambard-AI GH200 processors, all 396 fits take 12.2
hours of compute in total (median 175.0 seconds per run including job startup).

\begin{table}[!htbp]
\centering
\footnotesize
\setlength{\tabcolsep}{3.5pt}
\begin{tabularx}{\textwidth}{@{}l>{\centering\arraybackslash}X>{\centering\arraybackslash}X>{\centering\arraybackslash}X@{}}
\toprule
Metric & DABS (JAX)\newline 1~H200 (700\,W) & DABS (JAX)\newline 96~Xeon cores (700\,W) & Wiese et al.\ (Python)\newline 96~Xeon cores (700\,W) \\
\midrule
Parameters calibrated & 84 (16 groups) & 84 (16 groups) & 7 (4 cont., 3 binary) \\
\addlinespace[3pt]
Single-run / setting time & 0.90~min compiled\newline {\scriptsize (6.25~min first)} & 4.76~min eff.\newline {\scriptsize (6$\times$16 parallel)} & 41.2\,h (1 setting) /\newline 329.6\,h (8 settings) \\
\addlinespace[3pt]
Speedup vs.\ Wiese (1 run) & 2,741$\times$--21,924$\times$\newline {\scriptsize (395--3,164$\times$ first)} & 520$\times$--4,159$\times$\newline {\scriptsize (0~GPU)} & 1$\times$ baseline \\
\addlinespace[3pt]
Full 33-run / recipe time & 35.1~min\newline {\scriptsize (0.59~GPU-h)} & 2.80\,h\newline {\scriptsize (269~core-h)} & 41.2\,h / 329.6\,h\newline {\scriptsize (31,644~core-h)} \\
\addlinespace[3pt]
Speedup vs.\ Wiese (33 runs) & 70.4$\times$--564$\times$ & 14.7$\times$--118$\times$\newline {\scriptsize (0~GPU)} & 1$\times$ baseline \\
\addlinespace[3pt]
One 88-quarter simulation & 0.228\,s (1~GPU) & 1.072\,s (1~core) & 39.84\,s median (1~core) \\
\midrule
\multicolumn{4}{@{}l}{\emph{Secondary 64-core Xeon check (0~GPU, 5.26~draws/s for Wiese et al.)}} \\
1 run / 33 runs (speedup) & -- & 8.33~min (387--3,096$\times$)\newline 4.93\,h (10.9--87.3$\times$) & 53.8\,h (1 setting) /\newline 430.0\,h (8 settings) \\
\bottomrule
\end{tabularx}
\caption{Same-server calibration speed of DABS in JAX versus Wiese et al.\
\cite{wiese2024forecasting} for France on one 96-core Intel Xeon Platinum 8558
server (700\,W) with one power-matched NVIDIA H200 GPU (700\,W). Speedup ranges
span 1 to 8 binary-switch settings. DABS fits 84 parameters across 58 training dates on the 2019Q1 annual
re-estimation (refit) with identical optimiser steps on CPU and GPU (19, 32, 24,
20 and 21 steps across 5 overlapping runs). Simulation-based inference returns a
7-parameter posterior density, whereas each DABS run returns an 84-parameter point
estimate.}
\label{tab:comparison}
\end{table}

\paragraph{Confinement removal test (ablation).} To test whether requirement C5
(confined learning) matters in practice, we compare three training regimes across
five perturbed initialisations on the 2019Q1 annual refit and score them on the
four unseen 2019 quarters (Table~\ref{tab:confinement}). Under strict confinement,
DABS updates only named Tier-3 behavioural rules with every smoothing temperature
locked and the Tier-0 ledger closed. That confined fit reaches a five-start mean
training loss of 252.28 and unseen 2019 loss of 180.73 (horizon-averaged
AR(1)-normalised squared error) with zero accounting discrepancy. Unlocking the
goods-market smoothing temperature lets the optimiser stretch that smoothing width
by a mean factor of 1.904 (range 1.365 to 2.573). That drift yields virtually no
unseen gain (mean loss 180.50, and worse on run 4 at 168.14 against 168.03).

Lifting accounting conservation exposes a sharper temptation. Adding an
unconstrained post-step linear output corrector outside the double-entry ledger
artificially cuts training loss by 92.0 per cent (from 252.28 to 20.10) and lowers
unseen 2019 error to 162.23. That apparent gain works only by breaking Tier-0 conservation. It opens a mean
national-accounts ledger discrepancy of 1.344 percentage points per quarter on GDP
growth and 0.261 percentage points on consumption between the adjusted headline
series and the summed agent flows. Because historical forecast loss alone rewards this broken-ledger
adjustment, Section~\ref{sec:stress} tests what happens when the same adjustment
enters counterfactual downturn policy design.

\begin{table}[!htbp]
\centering
\footnotesize
\setlength{\tabcolsep}{4pt}
\begin{tabularx}{\textwidth}{@{}l>{\centering\arraybackslash}X>{\centering\arraybackslash}X>{\centering\arraybackslash}X>{\centering\arraybackslash}X@{}}
\toprule
Regime (5 runs, 2019Q1 refit) & Train loss & Unseen 2019 loss & Temp.\ drift & GDP ledger\newline discr.\ (pp/q) \\
\midrule
Confined DABS (Tier-3 only) & 252.28 & 180.73 & 1.000$\times$ & 0.000 \\
Unconfined temperature & 251.50 & 180.50 & 1.904$\times$ & 0.000 \\
Unconfined post-step correction & 20.10 & 162.23 & 1.000$\times$ & 1.344 \\
\bottomrule
\end{tabularx}
\caption{Controlled confinement test (ablation) on the 2019Q1 annual
re-estimation (refit) across five perturbed initialisations, scored on the four
unseen 2019 quarterly forecast dates (five-start mean of horizon-averaged
AR(1)-normalised squared error). Unlocking the goods-market smoothing temperature
stretches that smoothing width by 1.904$\times$ on average for only a 0.13 per
cent change on unseen dates. An unconfined post-step corrector outside the ledger
cuts training error by 92.0 per cent only by opening a 1.344 percentage point
quarterly GDP-growth ledger discrepancy (contrasting with the cumulative GDP-level
discrepancy in Table~\ref{tab:policy_confinement}).}
\label{tab:confinement}
\end{table}

\paragraph{Neural Tier-3 behavioural rule inside the closed ledger.} A natural
question is whether a neural network can learn an uncertain behavioural rule
inside a MADS without breaking accounting conservation. To test this, we attach a
401-parameter residual multilayer perceptron to household consumption planning
upstream of goods-market clearing and double-entry settlement. The network maps
six local household state inputs through two hidden layers of 16 units with
hyperbolic tangent activations and a zero-initialised scalar output layer, nesting
the hand-written rule identically before training. Starting from the trained
parametric model (base parameters frozen) on each of the five annual refits from
2015Q1 to 2019Q1 (42 to 58 training dates), Adam \cite{kingma2015adam} trains the
401 weights end to end. Each refit finishes in 85.6 to 96.9 seconds on one GH200
graphics processor.

The result confirms both halves of our model class. Placing the neural network
strictly inside Tier~3 preserves exact double-entry balance, recording zero
stock-flow violations and zero balance-sheet discrepancies at 2019Q4. All four
held-out Tier-2 stylised facts also remain intact, with inter-industry top-20-per-cent
firm output share at 66.01 per cent and bottom-versus-top quintile average
propensity to consume at 0.7455 against 0.7367. Peak non-performing loans stay at
2.52 per cent and consumer prices remain stable. At the same time, the neural rule lowers training loss on all five refits under
the start-0 summed multi-horizon AR(1)-normalised objective (887.52 to 873.37 at
2015Q1, and 1,106.91 to 1,087.04 at 2019Q1). That objective sums all four
horizons rather than averaging them across five starts as in
Table~\ref{tab:confinement}. Averaged across all five refits (20 unseen test
dates), out-of-sample error rises from 32.21 to 36.88 with zero of 20 date wins
(individual refits sit at 1.05 to 2.69 for 2015Q1 to 2018Q1 and 154.83 at 2019Q1). Confinement
thus guarantees accounting integrity even with learned neural rules, yet aggregate
quarterly series alone remain too scarce to identify 401 neural weights without
overfitting (Section~\ref{sec:prior}).

\subsection{Policy design, uncertainty quantification and stress testing}\label{sec:stress}

End-to-end differentiability lets us optimise dynamic policy paths and solve
inverse stress tests directly through the 38,219-agent French simulator at
interactive speed. At the 2019Q4 starting quarter, we test three downstream
capabilities. First, we optimise an eight-quarter central-bank rate path during a
severe downturn and measure the damage when accounting confinement is lifted.
Second, we restore 90 per cent empirical interval coverage (the share of unseen
outcomes falling inside the forecast range) via conformal calibration, and third,
we solve an 18-industry reverse stress test.

\begin{figure}[!htbp]
\centering
\includegraphics[width=\textwidth]{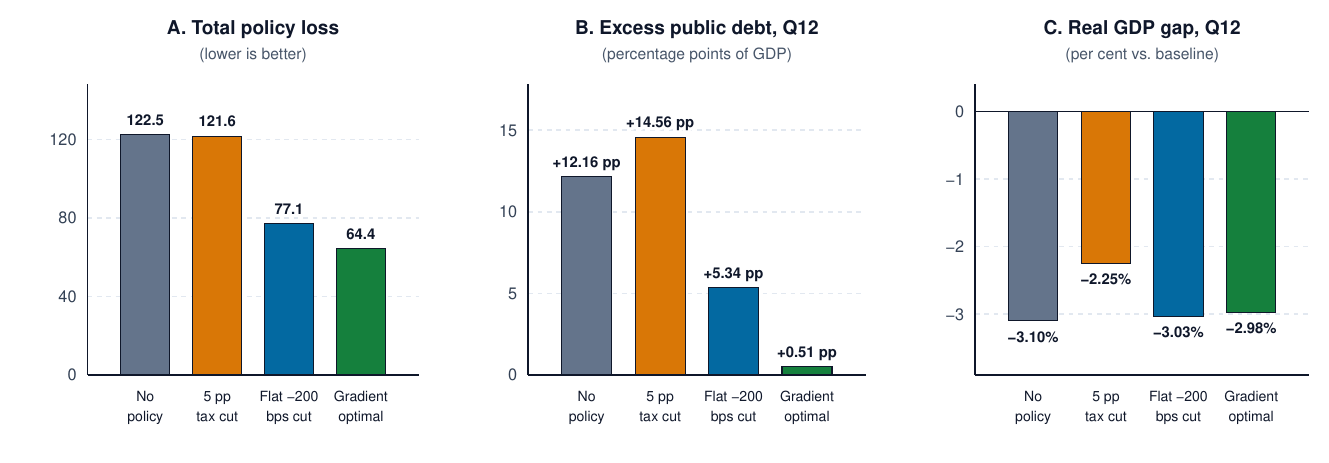}
\caption{Differentiable optimal dynamic monetary policy under a severe 12-quarter
French downturn (25 per cent export contraction plus 4 percentage point quarterly
labour separations from 2019Q4), comparing no policy, a 5 percentage point tax
cut, a flat $-200$ basis point rate cut and the gradient-optimal path. Gradient
optimisation on one GH200 GPU finds the eight-quarter rate-cut path in 5.49
seconds, cutting the quadratic composite policy loss (Equation~\eqref{eq:policy-loss})
by 47.4 per cent from 122.45 to 64.41 while holding excess public debt to 0.51
percentage points of GDP.}
\label{fig:sim-policy}
\end{figure}

\paragraph{Differentiable optimal dynamic monetary policy.} We first test whether
exact gradients can optimise an eight-quarter central-bank rate trajectory
$\Delta r_{1:8}$ directly through the 38,219-agent simulator during a severe
downturn. We impose a 12-quarter French downturn combining a 25 per cent export
contraction with a 4 percentage point quarterly labour-separation shock in
quarters one to four. Without policy action, real output falls 5.30 per cent at
quarter four (a $-3.10$ per cent output gap at quarter twelve) and unemployment
rises 4.73 percentage points at quarter four. Excess public debt (above the 2019Q4
opening debt-to-GDP ratio) reaches 12.16 percentage points of GDP
(Figure~\ref{fig:sim-policy}). Rather than grid searching policy rules, we compute reverse-mode gradients of a
quadratic composite policy loss,
\begin{equation}\label{eq:policy-loss}
J(\Delta r_{1:8}) = \sum_{t=1}^{12} \Bigl(w_{y}\tilde{y}_{t}^{2} + w_{\pi}\tilde{\pi}_{t}^{2} + w_{u}\Delta u_{t}^{2} + w_{d}\bigl(d_{t}^{\mathrm{ex}}\bigr)^{2}\Bigr).
\end{equation}
Here $\tilde{y}_{t}$, $\tilde{\pi}_{t}$, $\Delta u_{t}$ and $d_{t}^{\mathrm{ex}}$
denote the 12-quarter real output gap, inflation deviation, unemployment rise and
excess public debt, combined under fixed positive weights
$(w_{y}, w_{\pi}, w_{u}, w_{d})$ shared across every compared policy option.
Because France sits inside the euro area and faced a zero-to-negative policy rate
in 2019Q4 (while historical training held rates fixed in Section~\ref{sec:dabs}),
this unconstrained path is a sovereign shadow-rate counterfactual rather than an
executable euro-area policy. An effective lower bound would enter directly as a
box constraint on $\Delta r_{1:8}$.

On one GH200 GPU, gradient optimisation converges in 5.49 seconds to a
front-loaded rate cut averaging $-382.7$ basis points annualised (from $-384.1$
and $-385.9$ basis points in quarters one and two to $-378.1$ in quarter eight).
That path lowers total policy loss by 47.4 per cent (from 122.45 with no policy to
64.41) and holds excess public debt to 0.51 percentage points of GDP. As Panel~C
of Figure~\ref{fig:sim-policy} shows, quarter-twelve real output improves only
modestly under the rate cut ($-2.98$ per cent against $-3.10$ per cent with no
policy). Most of the 47.4 per cent loss drop therefore stems from lowering
sovereign debt-service costs and eliminating excess public debt. By contrast, a
naive 5 percentage point income-tax cut cushions quarter-twelve output to $-2.25$
per cent and household consumption to $-1.22$ per cent (bottom quintile) and
$-1.05$ per cent (top quintile). That tax cut, however, pushes excess public debt
to 14.56 percentage points and leaves total policy loss at 121.58. A flat $-200$ basis point rate cut reaches an
intermediate loss of 77.07, quarter-twelve output of $-3.03$ per cent and 5.34
percentage points of excess public debt.

\paragraph{Counterfactual cost of lifting confinement.} Because historical
forecast error alone rewarded the broken-ledger output corrector in
Table~\ref{tab:confinement}, we next test what happens when confinement breaches
enter the 2019Q4 downturn policy problem (Table~\ref{tab:policy_confinement}). We
run three experiments. First, we carry the historical linear post-step GDP
correctors directly into the downturn. Because the pooled corrector shrinks forecast swings towards zero (effective slope
0.215 across horizons one to four), it erases 78 per cent of the perceived
quarter-four output drop ($-1.16$ against $-5.30$ per cent true). It lowers
perceived policy loss from its true conserved value of 64.40 to 48.54 (64.40 sits
within 0.01 stopping tolerance of 64.41) and opens a 9.92 per cent mean GDP-level
ledger discrepancy (16.50 per cent peak). Uncorrupted unemployment and debt terms
nonetheless keep the chosen rate cut near $-382.9$ basis points. The
one-quarter-ahead corrector ($h = 1$, effective slope 1.269) bends the opposite
way, exaggerating the quarter-four drop to $-6.68$ per cent, raising perceived
loss to 74.23 and opening a 2.37 per cent mean ledger discrepancy.

Second, lifting confinement directly inside policy optimisation lets gradient
descent exploit the relaxation instead of stabilising the economy. Unlocking the
goods-market smoothing temperature drives it straight to its 5.0 times upper bound
to report a lower perceived loss (62.46 against 64.41). That drift shifts rates by
1.69 basis points on average (3.58 basis points maximum) and raises true
fixed-temperature loss to 64.44.

Allowing an unconfined post-step residual outside Tier~0 causes a far larger
failure, even when capped at the 1.344 percentage point quarterly discrepancy of
Table~\ref{tab:confinement}. Rather than cutting interest rates enough to support
demand, the optimiser manufactures $+4.72$ per cent of phantom quarter-four output
and $-14.76$ percentage points of phantom quarter-twelve debt. This accounting
leak understates true conserved policy loss by 30.4 per cent, reporting 45.94
against 65.99 true and 64.41 confined. The optimiser under-eases policy rates by
48.8 basis points (cutting less aggressively, to $-333.8$ rather than $-382.7$
basis points), and true excess public debt more than triples from 0.51 to 1.73
percentage points of GDP. Removing the cap widens that failure to a 30.8 per cent
loss understatement, 50.6 basis points of rate under-easing and 1.78 percentage
points of excess debt.

Third, we test how historical smoothing-temperature drift propagates into later
policy advice across all five unlocked-temperature fits of
Table~\ref{tab:confinement} (mean drift 1.904 times). On four of those runs,
policy rates shift modestly by 0.10 to 2.18 basis points while perceived fiscal
exposure moves noticeably (cutting perceived excess debt on run 1 from 4.92 to
3.07 percentage points). On run 3, where historical temperature drifted by 2.573
times, the optimised rate path diverges by 140.7 basis points on average and
raises true confined policy loss from 87.24 to 88.28. Across all five runs, that
drift gives a 28.68 basis point mean rate divergence.

\begin{table}[!htbp]
\centering
\footnotesize
\setlength{\tabcolsep}{2.2pt}
\begin{tabularx}{\textwidth}{@{}l>{\centering\arraybackslash}X>{\centering\arraybackslash}X>{\centering\arraybackslash}X>{\centering\arraybackslash}X>{\centering\arraybackslash}X@{}}
\toprule
Policy regime (2019Q4 downturn) & Mean rate (bps) & Perceived loss & True loss & Excess debt,\newline Q12 (pp GDP) & Mean GDP ledger\newline discr.\ (\%) \\
\midrule
Confined DABS (baseline) & $-382.7$ & 64.41 & 64.41 & 0.51 & 0.00 \\
Hist.\ post-step ($h=1$, slope 1.269) & $-382.5$ & 74.23 & 64.41 & 0.51 & 2.37 \\
Hist.\ post-step (pooled, slope 0.215) & $-382.9$ & 48.54 & 64.40 & 0.50 & 9.92 \\
Policy unlocked temp.\ ($5.0\times$) & $-381.0$ & 62.46 & 64.44 & 0.55 & 0.00 \\
Policy post-step (capped 1.344 pp/q) & $-333.8$ & 45.94 & 65.99 & 1.73 & 3.82 \\
Policy post-step (unbounded) & $-332.0$ & 45.76 & 66.12 & 1.78 & 3.85 \\
\bottomrule
\end{tabularx}
\caption{Counterfactual policy damage from lifting requirement C5 (confined
learning) during the 2019Q4 French downturn (12-quarter horizon, 25 per cent
export shock plus 4 percentage point labour separations). Rows 2 and 3 propagate linear historical GDP-growth correctors fitted on
one-quarter ($h = 1$) or pooled horizons ($h = 1\text{--}4$). Row 3's true
composite policy objective (loss) of 64.40 sits within 0.01 stopping tolerance of
the 64.41 baseline. Lifting accounting confinement during policy design
understates true policy loss by 30.4 to 30.8 per cent, under-eases policy rates by
48.8 to 50.6 basis points and more than triples quarter-twelve excess public debt.}
\label{tab:policy_confinement}
\end{table}

\begin{figure}[!htbp]
\centering
\includegraphics[width=\textwidth]{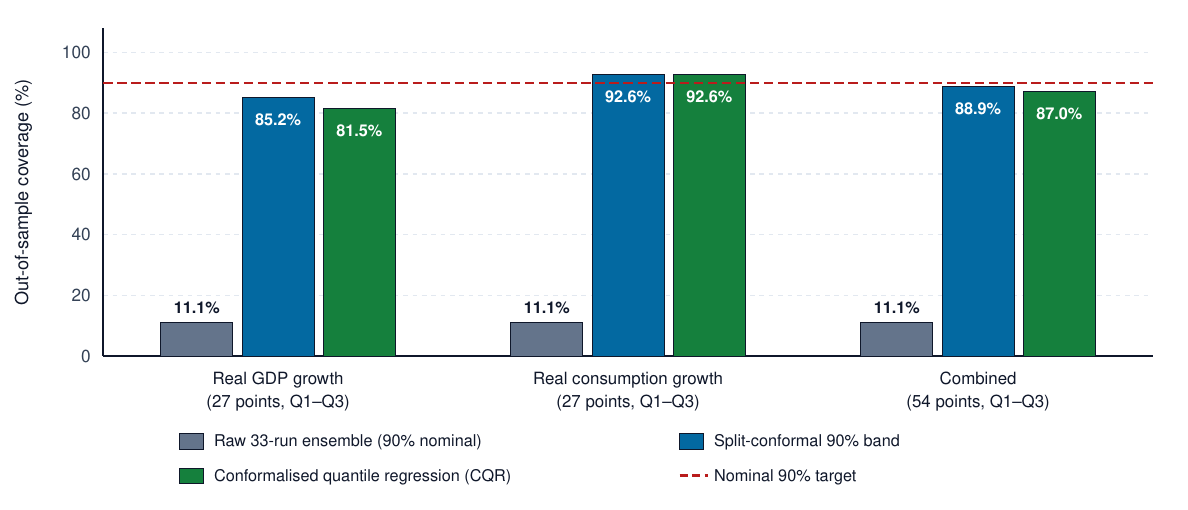}
\caption{Empirical coverage (the share of unseen outcomes falling inside the
interval) for target 90 per cent prediction bands on unseen French quarters across
nine forecast origins from 2016Q1 to 2018Q1 and horizons one to three (targets
through 2018Q4, giving 27 origin-horizon points each for real GDP growth and
quarterly consumption growth, 54 combined). Split-conformal calibration
\cite{lei2018distribution} fitted on 48 points from 2012Q1 to 2015Q4 origins lifts
coverage from 11.1 per cent raw to 88.9 per cent combined (85.2 per cent GDP at
1.901 pp width, 92.6 per cent consumption at 1.295 pp width), while conformalised
quantile regression \cite{romano2019conformalized} achieves 87.0 per cent combined
(81.5 per cent GDP, 92.6 per cent consumption).}
\label{fig:sim-conformal}
\end{figure}

\paragraph{Conformal 90 per cent forecast-uncertainty intervals.} To test whether
post-hoc calibration can repair underdispersed agent-based ensembles without
retraining, we evaluate target 90 per cent prediction intervals on unseen French
quarters \cite{lei2018distribution, romano2019conformalized}. We score 27 unseen
origin-horizon pairs per series, covering horizons one to three across nine
origins from 2016Q1 to 2018Q1 (targets through 2018Q4). On those pairs, the raw 90
per cent spread of the 33 trained models captures only 11.1 per cent of realised
output growth (mean width 0.393 percentage points, or 0.00393 log points). It
likewise captures only 11.1 per cent of realised quarterly consumption growth
across those three horizons (mean width 0.156 percentage points, or 0.00156 log
points). We calibrate post-hoc split-conformal \cite{lei2018distribution} and
conformalised quantile regression \cite{romano2019conformalized} margins strictly
on the earlier 2012Q1 to 2015Q4 origins (48 origin-horizon pairs per series,
covering 16 origins across horizons one to three). Split-conformal calibration
lifts empirical coverage to 85.2 per cent on output (1.901 percentage point width)
and 92.6 per cent on consumption (1.295 percentage point width), giving 88.9 per
cent combined across 54 points. Conformalised quantile regression reaches 81.5 per
cent on output (2.014 percentage points) and 92.6 per cent on consumption (1.393
percentage points), or 87.0 per cent combined (Figure~\ref{fig:sim-conformal}).
Because overlapping multi-horizon time-series residuals violate strict
exchangeability, finite-sample guarantees do not apply literally and these figures
serve as an empirical temporal-split validation.

\paragraph{Reverse stress test over 18 industries.} Finally, we ask whether direct
gradients can invert the simulator to find the smallest sectoral shock that
triggers a target macroeconomic stress. At the 2019Q4 starting quarter, we add an
extra job-separation rate $\delta_{j} \in [0, 0.08]$ to each of the 18 industries
over quarters one to four. Shock size is measured by the weighted Euclidean norm
\begin{equation}\label{eq:stress-norm}
\lVert \delta \rVert_{w} = \left(\sum_{j=1}^{18} w_{j}\bigl(100\,\delta_{j}\bigr)^{2}\right)^{1/2}.
\end{equation}
Here $100\,\delta_{j}$ is industry $j$'s added quarterly separation rate in
percentage points, and $w_{j}$ is its opening employment share ($\sum_{j} w_{j}=1$,
or $w_{j}=1/18$ under equal weights). A structural ceiling limits how far
unemployment can move before search begins. Reflecting the proportional
opening-state transient noted in Section~\ref{sec:dabs} (rather than France's
headline 2019Q4 rate), unshocked eight-quarter peak unemployment stands at 24.09
per cent. Pushing every industry to its 8 percentage point cap lifts that peak to
24.64 per cent (a 0.55 percentage point ceiling). That ceiling sits far below the
4.73 percentage point downturn rise above because an export collapse cuts firm
vacancies, whereas pure separation shocks trigger immediate replacement vacancies.

\begin{figure}[!htbp]
\centering
\includegraphics[width=\textwidth]{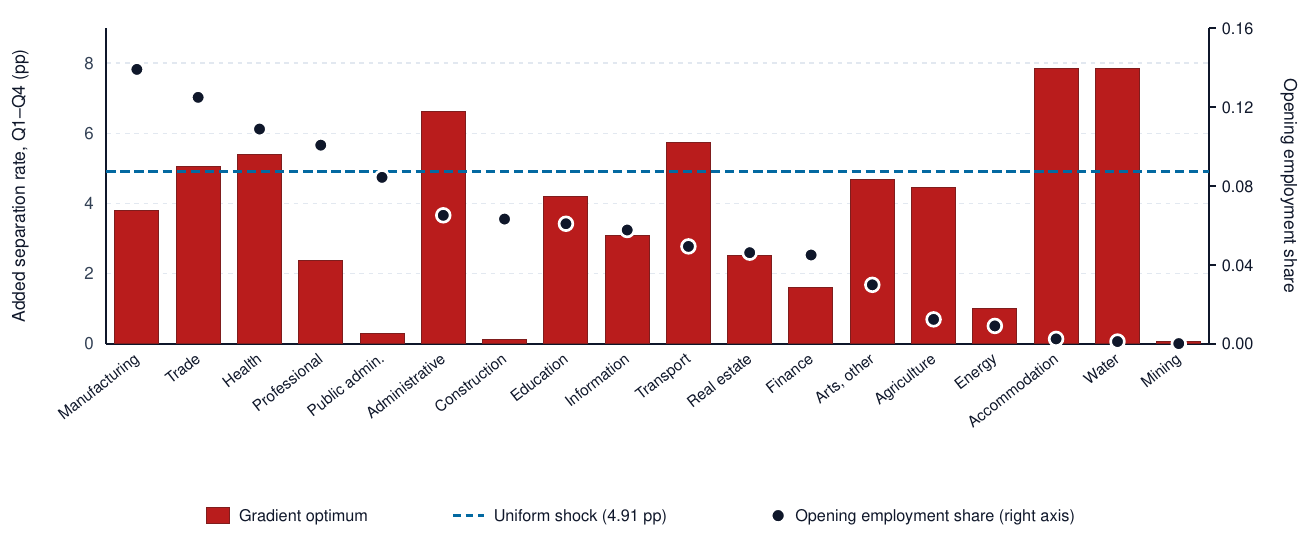}
\caption{Reverse stress test over 18 industry labour-separation shocks from 2019Q4
on trained DABS (exact investment floor, target rise of 0.40 percentage points in
eight-quarter peak unemployment), measured by the employment-weighted norm in
Equation~\eqref{eq:stress-norm}. Direct gradient search finds a targeted sectoral
shock 16.94 per cent smaller than the uniform shock benchmark (dashed line, 4.91
percentage points), ordered by opening employment share (dots, right axis).}
\label{fig:sim-stress}
\end{figure}

Targeting an interior rise of 0.40 percentage points (to 24.49 per cent), all
eight gradient initialisations converge cleanly. Under employment weights with the
exact investment floor, hitting that target uniformly requires a shock of size
4.906 (4.91 percentage points per industry). Direct gradient search instead finds
a targeted pattern of size 4.075, which is 16.94 per cent smaller
(Figure~\ref{fig:sim-stress}). Switching the investment floor from exact to smooth
changes that saving by only 0.45 percentage points, to 16.49 per cent (size 4.098
against 4.907 uniform). That small shift confirms that the gain reflects sectoral
heterogeneity rather than a smoothing artefact. Employment weights charge a
smaller norm penalty per percentage point on small sectors with high separation
sensitivity. The employment-weighted optimum therefore loads near the 8 percentage
point cap on accommodation (7.85 percentage points) and water (7.84 percentage
points) while leaving mining near zero. Under equal weights, the minimum shock
drops to size 3.343 (31.87 per cent smaller than uniform). It instead concentrates
on the largest employers, led by manufacturing (7.11 percentage points), trade
(6.40), health (5.83) and administrative services (5.68).

\section{Discussion}\label{sec:discussion}

The multi-agent differentiable simulator gives multi-agent systems the tools that
differentiable simulation gave physical ones. Exact derivatives of the smoothed
program replace the repeated forward runs of gradient-free calibration, making
deep-learning optimisers, graphics hardware and learned components directly
usable. DABS compiles the 38,219-agent French economy onto one NVIDIA GH200
graphics processor, computing the eight-output derivative matrix (Jacobian) by
batched backward (reverse-mode) differentiation in 2.80 forward simulations and
running 88 quarters in 0.205 seconds.

The class adds ranked structure to earlier differentiable multi-agent models by
stating which model parts are known and how certainly. Every payment clears
through a closed double-entry ledger with zero stock-flow violations and zero
balance-sheet discrepancies, so training cannot achieve lower forecast error by
unbalancing accounts (Section~\ref{sec:dabs}). As the controlled confinement test
in Table~\ref{tab:confinement} confirms, adding an unconfined post-step corrector
outside the ledger cuts training error sharply yet opens a 1.344 percentage point
quarterly GDP-growth ledger discrepancy. When these breaches enter the 2019Q4
downturn policy exercise, the failure becomes operational
(Table~\ref{tab:policy_confinement}). Propagating the pooled historical corrector
opens a 9.92 per cent mean GDP-level ledger discrepancy. Lifting accounting
confinement during policy optimisation understates true policy loss by 30.4 per
cent, under-eases policy rates by 48.8 basis points and more than triples excess
public debt. Because learning stays confined to named Tier-3 parameters with all
smooth surrogate temperatures fixed, recorded gradients name exactly which
quantities the forecast objective cannot reach.

The class is not specific to economics. The \texttt{mads-jax} library already
implements and audits two compact non-economic reference models alongside its
small stock-flow consistent economy (Section~\ref{sec:madsjax}). Its 10,000-person
epidemic simulator keeps population conservation across compartments in Tier~0, a
dated stay-at-home decree in Tier~1, a held-out final-size regularity in Tier~2
and contact transmission rules in Tier~3. Its bounded-confidence opinion-dynamics
simulator keeps typed relations, smooth surrogates and temperature confinement
while its Tier-0 invariant set is empty. Such a model must still supply a ranking
of what it knows, because the ratio of parameters to data that motivates the prior
holds there too.

The definition separates what can be checked from what must be argued. Its four
conditions (Section~\ref{sec:confine}) are properties of the program, and a test
can confirm or refute each of them. The ranking of evidence is the method by which
a modeller places quantities in tiers, and it remains a practice. Two modellers
may place the same quantity in different tiers. The class guarantees only that
each placement is declared and enforced, so that a disagreement about it is
visible in the program rather than hidden in the code.

The class also has costs. Smooth surrogates bias dynamics near points where
derivatives jump, so scoping smoothing strictly to discrete decisions on the
training path and holding all temperatures fixed prevents the optimiser from
exploiting approximation bias (Section~\ref{sec:confine}). Unlocking the
goods-market temperature stretches it by 1.904 times on average in historical
fitting for negligible out-of-sample gain (Table~\ref{tab:confinement}). During
policy optimisation that temperature hits its 5.0 times bound directly, and the
run with the largest historical drift shifts rates by 140.7 basis points
(Table~\ref{tab:policy_confinement}). Switching the investment floor from exact to
smooth in the reverse stress test changes the optimal shock advantage by only 0.45
percentage points (Section~\ref{sec:stress}). Gradients through long horizons can
still become stiff, which four-quarter training windows and 12-quarter policy
horizons keep numerically well behaved. Enforcing full structural fidelity also
requires implementation effort, since every flow must be booked and every agent
class specified. Above all, gradient training optimises the objective it is given
and nothing else.

The same-server speed comparison against Wiese et al.\ \cite{wiese2024forecasting}
separates hardware acceleration from the computational return to
differentiability (Table~\ref{tab:comparison}). On identical 96-core Intel Xeon silicon with zero graphics hardware, fitting 84
parameters by reverse-mode gradients runs 520 to 4,159 times faster per run than
simulation-based inference over seven parameters (14.7 to 118 times faster across
all 33 runs). Moving DABS from those 96 Xeon cores to one power-matched 700-watt
H200 graphics processor adds a 4.79 to 5.27 times hardware lift. That combined
speedup reaches 2,741 to 21,924 times per compiled run and 70.4 to 564 times
across all 33 runs. The two methods return
different statistical objects, since simulation-based inference estimates a joint
posterior density whereas each DABS run returns one point estimate. Post-hoc
conformal calibration bridges that gap by supplying calibrated 90 per cent
prediction intervals out of sample (Section~\ref{sec:stress}).

These results define the scope of this empirical evaluation. Separating DABS's
conserved accounting core from data-supplied institutional tables and opening
balance sheets lets the same engine extend directly to other countries and to open
cities. Even on a single economy, its outputs depend on training strategies that
this work has not exhausted. Curricula over horizons, Tier-2 soft penalties in the
training objective and learned corrections of the initial state are all compatible
with the class. As Section~\ref{sec:multistart} shows, a 401-parameter neural
Tier-3 consumption rule trains end to end inside the closed ledger without
breaking Tier-0 accounting or Tier-2 regularities. Aggregate quarterly series
alone, however, remain too scarce to identify its weights without overfitting. Beyond
economics, the same MADS construction applies to other multi-agent systems, among
them supply chains, energy networks, living tissues and epidemics with resource
constraints.

The French DABS instantiation evaluated here still has important limitations.
Historical forecast dates are scored on currently published national accounts
rather than real-time data vintages. Moreover, aggregate time series leave many
behavioural parameters weakly identified: the Jacobian spectrum at the 2019Q1
baseline has only 4 of 84 singular values above a tenth of the largest (15 above a
hundredth). In a supplementary noiseless synthetic-twin diagnostic archived in
\texttt{MADS-Replication}, all 12 perturbed starts converged in 8 to 16
Levenberg--Marquardt steps. Every run reduced Euclidean distance to the true
parameter vector (from 2.61--3.30 down to 2.28--2.76), confirming that gradient
training recovers identified directions without diverging when observation noise
is absent.

\section{Conclusion}\label{sec:conclusion}

We defined the multi-agent differentiable simulator as a model class that joins
heterogeneous agent types, typed interaction networks and agent--aggregate
feedback inside one differentiable program. Domain knowledge enters through a
four-tier certainty prior, and confined learning restricts gradients strictly to
uncertain Tier-3 behavioural rules while locking Tier-0 conservation laws, Tier-1
institutional records and smooth approximation (surrogate) temperatures. We
enforced this contract before compilation in \texttt{mads-jax}, a reusable
double-precision JAX library covering static ontology checks, double-entry ledgers
and trace-time gradient confinement.

Evaluated on 38,219 French agents in DABS, end-to-end backward (reverse-mode)
differentiation makes multi-parameter calibration and inverse design practical
without sacrificing accounting integrity. On identical 96-core Xeon processors,
DABS calibrates 84 parameters 520 to 4,159 times faster per run than a
seven-parameter gradient-free benchmark (2,741 to 21,924 times on one H200).
Across 48 unseen quarters, gradient training cuts mean squared forecast error by
13.2 per cent and leads every tested baseline on 2008 to 2014 GDP growth. Direct
gradients optimise an eight-quarter downturn policy-rate path in 5.49 seconds and
solve an 18-industry reverse stress test. Breaking accounting conservation during
policy design understates true policy cost by 30.4 per cent, under-eases policy
rates by 48.8 basis points and more than triples excess public debt.

These findings also mark clear boundaries and next steps. Aggregate quarterly
series identify only a low-dimensional subspace of behavioural rules and remain
too scarce to train large neural closures without overfitting, and historical
backtests rely on currently published accounts rather than real-time vintages.
Post-hoc conformal calibration restores 88.9 per cent empirical coverage on unseen
quarters without retraining. Future work can extend DABS across multiple countries
and open cities, pair neural Tier-3 rules with richer microdata, evaluate real-time
vintages and validate the same \texttt{mads-jax} contract in full non-economic
simulators.

\section*{Acknowledgements}

MU acknowledges funding from the Becas Chile Doctorado en el Extranjero scholarship. This work was supported by the Engineering and Physical Sciences Research Council [grant number UKRI5149] and other sponsors of BOLD.

The authors acknowledge the use of resources provided by the Isambard-AI National AI Research Resource (AIRR). Isambard-AI is operated by the University of Bristol and is funded by the UK Government's Department for Business, Innovation, Science and Trade (DBIST) via UK Research and Innovation; and the Science and Technology Facilities Council [ST/AIRR/I-A-I/1023]~\cite{mcintoshsmith2024isambardaileadershipclasssupercomputer}.

\section*{Code and data availability}

Replication scripts, aggregate outputs, public French national accounts (2003Q1 to
2019Q4) and figure code are publicly available on GitHub at
\url{https://github.com/murzua7/MADS-Replication}.
The domain-general \texttt{mads-jax} library implementing ontology checks,
trace-time confinement checks, the conserving compiler and reference models is
publicly available at \url{https://github.com/murzua7/mads-jax}.
No proprietary microdata are included.

{\raggedright

}

\end{document}